\documentclass[11pt]{article}

\usepackage[final]{acl}

\usepackage{times}
\usepackage{latexsym}
\usepackage[T1]{fontenc}
\usepackage[utf8]{inputenc}
\usepackage{microtype}
\usepackage{inconsolata}
\usepackage{graphicx}

\usepackage{amsmath}
\usepackage{amssymb}
\usepackage{booktabs}
\usepackage{multirow}
\usepackage{colortbl}
\usepackage{enumitem}
\usepackage{listings}
\usepackage[capitalize,noabbrev]{cleveref}
\usepackage[framemethod=TikZ]{mdframed}

\definecolor{ExampleBg}{HTML}{ffffff}
\definecolor{ExampleTitle}{HTML}{629677}
\newcounter{example}

\mdfdefinestyle{examplestyle}{
    roundcorner=5pt,
    backgroundcolor=ExampleBg,
    linecolor=ExampleTitle,
    outerlinewidth=0.3pt,
    frametitlebackgroundcolor=ExampleTitle,
    frametitlefont={\bfseries\color{white}},
    skipabove=10pt,
    frametitleaboveskip=3pt,
    frametitlebelowskip=3pt,
}

\newenvironment{example*}[1][]{%
    \ifstrempty{#1}%
        {\mdframed[style=examplestyle]}%
        {\mdframed[style=examplestyle, frametitle={#1}]}%
}{%
    \endmdframed
}
\crefname{example}{Example}{Examples}

\newcommand{\method}{\textsc{ReValue}}
\crefname{section}{Sec.}{Secs.}
\crefname{figure}{Fig.}{Figs.}
\crefname{appendix}{Appendix}{Appendices}

\title{ReValue: Betting Against the Majority in Prediction Markets\\Reduces Conformity and Improves Multi-Agent Reasoning}

\author{Justin Chih-Yao Chen$^{1}$ \quad Zaid Khan$^{1}$ \quad Joykirat Singh$^{1}$ \quad Runchu Tian$^{1}$ \\
  {\bf Hyunji Lee$^{1}$ \quad Elias Stengel-Eskin$^{2}$ \quad Mohit Bansal$^{1}$} \\
  $^{1}$UNC Chapel Hill \quad $^{2}$The University of Texas at Austin}

\begin{document}
\maketitle

\begin{abstract}
Multi-agent reasoning often aggregates the answers from several large language model (LLM) agents by voting or by discussion.
However, they both have specific limitations, especially on hard problems.
Majority voting selects the most frequent answer, so it discards correct answers that are not in the majority.
Discussion lets agents read each other's solutions to reach a consensus, but agents tend to conform to the majority regardless of its correctness.
Motivated by prediction markets, a human institution in which betting against a wrong majority is the most profitable action, we propose \method{}, a training-free framework in which agents \emph{bet} on candidate answers.
\method{} opens a market whose prices follow how often each answer appears, so that minority answers are cheap and pay the most when they are correct.
Experiments on seven benchmarks with three open-weight models show that \method{} outperforms single-model and multi-agent baselines, improving over the strongest baseline by $3.7\%$ on HLE, $6.0\%$ on BeyondAIME, $8.6\%$ on ARC-AGI-1, and $18.5\%$ on ARC-AGI-2.
On HLE, \method{} recovers more correct minority answers than a discussion ($53.9\%$ vs. $47.1\%$), and its agents overturn a correct majority less than half as often ($6.4\%$ vs. $15.4\%$).
Finally, we show that a small amount of labeled data is enough to predict when the market beats simple voting, and choosing between the two with this prediction further improves accuracy.\footnote{Code: \href{https://github.com/dinobby/ReValue}{https://github.com/dinobby/ReValue}}
\end{abstract}

\begin{figure*}[t]
    \centering
    \includegraphics[width=\linewidth]{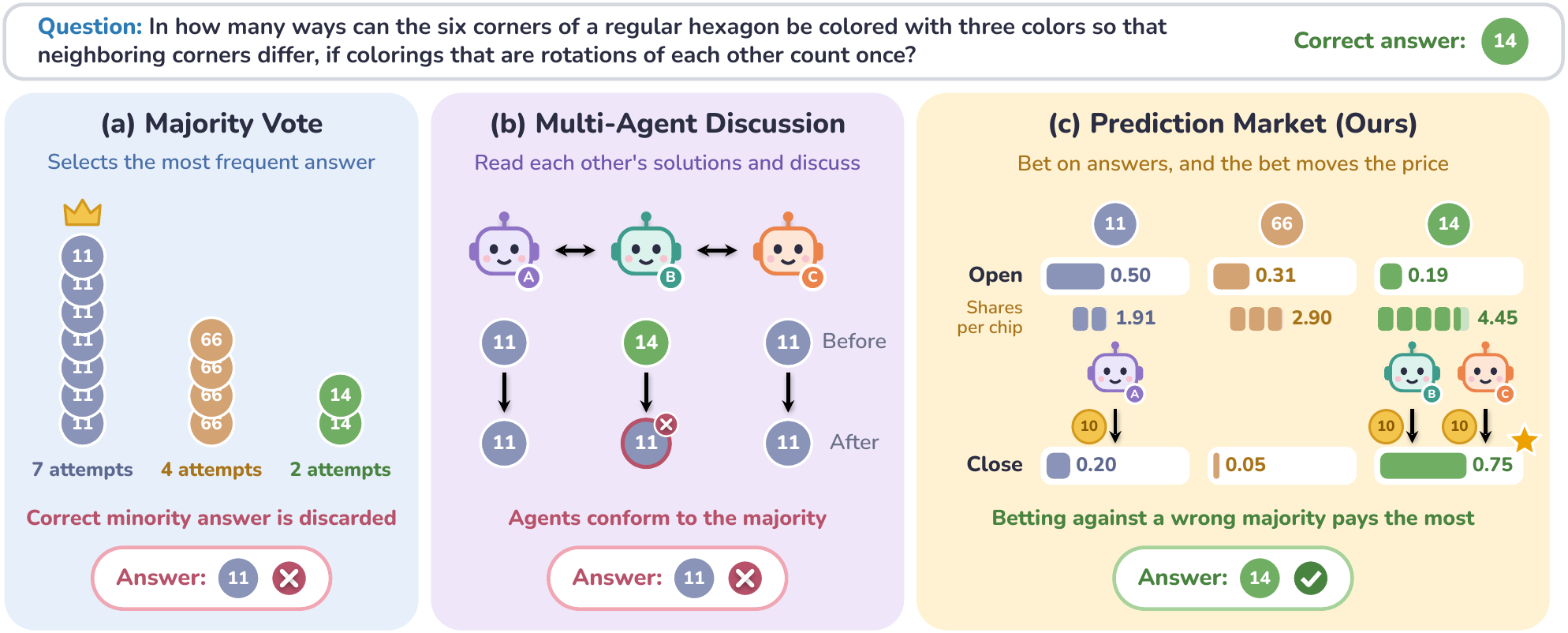}
    \vspace{-1.5em}
    \caption{Main differences between \method{} and prior ways of aggregating LLM outputs. (a) Majority voting counts how often each answer appears, but it discards every non-majority answer regardless of its correctness. (b) In a multi-agent discussion, an agent that holds the correct minority answer tends to conform to the majority. (c) In \method{}, we let agents bet chips on the answers. The answer with 2 attempts is the cheapest when the market opens (4.45 shares per chip against 1.91 shares per chip of the majority answer), and this correct minority answer is selected because it closes with the highest price.}
    \label{fig:intro}
    \vspace{-0.5em}
\end{figure*}

\section{Introduction}
\label{sec:intro}

Sampling a language model several times and returning the most frequent answer, known as Self-Consistency \citep{wang2023selfconsistency}, is one of the most common ways to scale test-time compute for better accuracy \citep{brown2024monkeys,chen2024morecalls}.
However, on the harder problems, it is often the \emph{incorrect} answer that repeats across samples and models \citep{kim2025correlated}, while the correct answer appears only once or twice \citep{prelec2017solution,zhao2025majority,ai2026beyond}.
To check this empirically, we sample 15 solutions from three open-weight models on Humanity's Last Exam (HLE) \citep{phan2026hle}.\footnote{Hereafter, we call these sampled solutions \emph{attempts}}
A correct answer is present in these 15 attempts on $47\%$ of the questions, yet the majority vote is correct on only $25.5\%$.
In other words, on nearly half of the questions where the agents have already found the correct answer, voting fails to recognize it.

To address this, past work has explored multi-agent discussion \citep{du2024debate,chen2024reconcile,liang2024divergent}, in which every agent can read the solutions of the others and may revise its own answer.
While discussion can flip an incorrect answer to a correct one, the opposite can also happen, i.e., an already correct answer is flipped to an incorrect one, which often cancels out the improvements or even harms the overall performance \citep{chen2025magicore}.
Conformity plays an important role in these harmful flips \citep{weng2025conformity,zhu2025conformity,choi2025debatevote}.
An agent that sees its peers supporting a different answer tends to move toward that answer regardless of whether the peers are right, and even agents that initially hold the correct majority answer abandon it $15.4\%$ of the time on HLE.
We as humans show a similar pattern.
People also prefer to be wrong together rather than right alone \citep{asch1956studies,banerjee1992herd,bikhchandani1992fads,lorenz2011social}.
One mechanism that human institutions use against this behavior is the \emph{prediction market} \citep{wolfers2004prediction,arrow2008promise}, in which a trader profits the most from holding a correct opinion that few others share.
Motivated by this analogy, we ask: \textit{if an LLM agent knows that minority answers pay more when they are correct, does it examine them more carefully, bet against the majority when a minority answer checks out, and stay with the majority when it does not?}

To this end, we propose \method{}, a training-free multi-agent prediction market framework in which LLM agents neither vote on the candidate answers nor debate them, but \textbf{bet} on them (see \cref{fig:intro} for a broad overview).
In \method{}, the traded goods are the candidate answers to a question.
One share of an answer pays one chip if the answer is correct and nothing otherwise, and every purchase raises the price of that answer and lowers the prices of the others \citep{hanson2003combinatorial,hanson2007lmsr}.
Our hypothesis is that this incentive makes agents \emph{disagree at the right times}.
Betting on a rare answer that few attempts reach is cheap, so betting against the majority pays the most when the majority is wrong and the chosen answer is correct, and the agent will also lose chips by betting against the majority when it is already correct.

Given a question, \method{} begins by sampling $k$ attempts from $N$ agents and condensing each attempt into a short solution.
Each agent receives 10 chips per question, and the chips will not accumulate but being reset for each question.
Then, \method{} operates in three stages.
(1) \emph{Listing}: \method{} groups identical answers and lists only the answers that at least two attempts reach. The opening price of each listed answer follows its attempt count (the more attempts, the higher the price).
(2) \emph{Betting}: each agent checks one condensed solution per listed answer and bets up to 10 chips without seeing what other agents do.
(3) \emph{Trading}: when the agents' first choices differ, \method{} shows them the updated prices, \emph{but not each other's arguments}, and lets them trade once more.
\method{} then returns the answer with the highest price.
This design offers two main advantages: (1) unlike voting, the agents can bet on a correct minority answer, so a correct answer with few attempts can still win, and (2) unlike discussion, the agents do not read each other's arguments, which reduces harmful conformity.

We evaluate \method{} on seven benchmarks spanning expert-level questions (HLE; \citealp{phan2026hle}), competition mathematics (BeyondAIME; \citealp{bytedance2025beyondaime}), abstract reasoning (ARC-AGI-1 and ARC-AGI-2; \citealp{chollet2019measure,chollet2026arcagi2}), and multiple-choice question answering (GPQA-Diamond, MMLU-Pro, and SuperGPQA; \citealp{rein2024gpqa,wang2024mmlupro,du2026supergpqa}), using Gemma-4-31B \citep{gemma2026gemma4}, Muse-Glimmer-30B \citep{muse2026glimmer}, and Qwen3.8-27B \citep{qwen2026qwen38} as the agents.
Results show that \method{} achieves the highest accuracy on average.
The margin is widest on open-ended reasoning tasks, where \method{} improves over the strongest baseline by $3.7\%$ on HLE, $6.0\%$ on BeyondAIME, $8.6\%$ on ARC-AGI-1, and $18.5\%$ on ARC-AGI-2.
Moreover, our analysis shows that (a) with just $k = 3$ attempts, \method{} already outperforms strong baselines at a matched token count, (b) Self-Consistency saturates early as we scale it up to $k = 40$ samples, and token-matched \method{} outperforms it by $7.0\%$ on HLE, (c) using three different models performs better than using three instances of one model, and (d) around 100 labeled questions are enough to predict when the market is better than voting.
In summary, our primary contributions are:
\begin{itemize}[nosep, wide=0pt, leftmargin=*]
    \item We propose \method{}, a training-free multi-agent framework in which agents bet on candidate answers in a prediction market.
    \item Experiments on seven benchmarks with three open-weight models show that \method{} outperforms single-model and multi-agent baselines by up to $18.5\%$.
    \item We show that \method{} reduces conformity, with agents abandoning a correct majority $6.4\%$ of the time against $15.4\%$ in a discussion, and we give a label-efficient criterion for choosing between the market and voting on a new task.
\end{itemize}

\begin{figure*}[t]
    \centering
    \includegraphics[width=\linewidth]{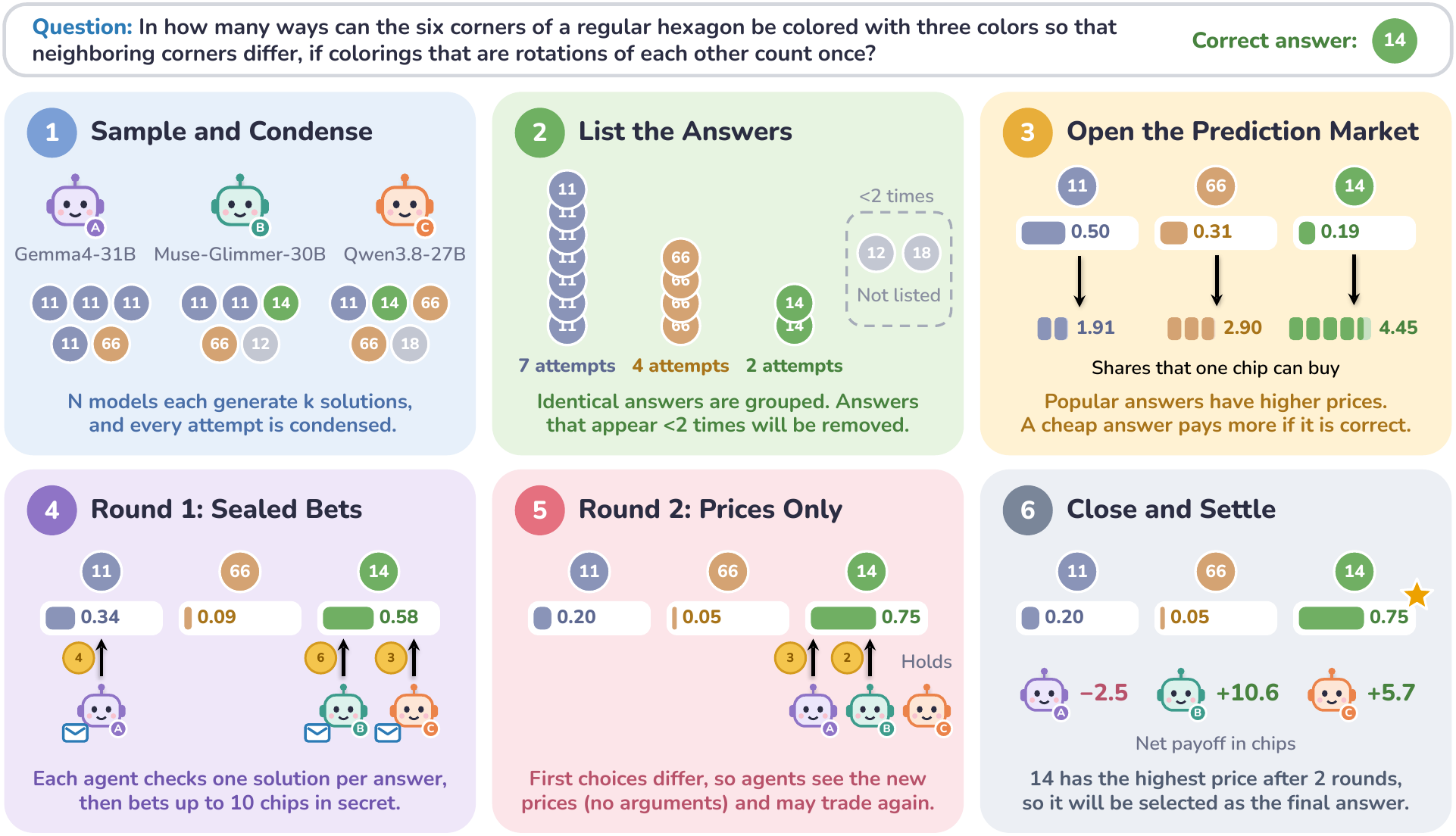}
    \vspace{-1.5em}
    \caption{Overview of \method{}. (1) Sample and Condense: $N = 3$ agents answer the question five times each ($k = 15$ attempts), and every attempt is condensed into a short solution. (2) List the Answers: identical answers are grouped, and those reached at least twice are listed. (3) Open the Market: opening prices follow how many of the 15 attempts reach each answer, so an answer with fewer attempts is cheaper. (4) Sealed Bets: each agent checks one solution per listed answer and bets up to 10 chips without seeing the other agents. (5) Round 2: because the first choices differ, the agents see the updated prices and may trade once more. (6) Close and Settle: the market returns the answer with the highest price, which is 14, whereas voting would return 11 here.}
    \label{fig:method}
    \vspace{-0.5em}
\end{figure*}

\section{Related Work}
\label{sec:related}

\noindent\textbf{Test-Time Scaling and Answer Aggregation.}
A large body of work improves LLM reasoning by spending more compute at test time, most commonly by sampling several solutions and aggregating their answers \citep{wang2023selfconsistency,brown2024monkeys,chen2024morecalls}.
Aggregation by frequency follows the wisdom of crowds \citep{galton1907vox}, which fails when errors are correlated across samples and models \citep{kleinberg2021monoculture,kim2025correlated}.
Recent work therefore looks beyond frequency, by weighting answers with second-order information about what other respondents will say \citep{prelec2017solution,ai2026beyond} or by training an aggregator model with reinforcement learning \citep{zhao2025majority}.
Different from these, \method{} requires no training and no extra elicitation of predictions about other agents.
\method{} uses the attempt counts only to set the opening prices, which creates an incentive to bet on an unpopular but correct answer.

\noindent\textbf{Multi-Agent Discussion and Conformity.}
Multi-agent frameworks let several LLM agents exchange and refine solutions.
These include multi-agent debate \citep{du2024debate,liang2024divergent}, ReConcile \citep{chen2024reconcile}, Mixture-of-Agents \citep{wang2025moa}, and self-organizing communication graphs \citep{tastan2026selforg}.
However, a growing line of work shows that LLM agents conform to the majority and to confident peers \citep{weng2025conformity,zhu2025conformity}, and questions how much debate adds over a simple vote \citep{choi2025debatevote}.
\method{} differs from these works in that it gives agents an explicit incentive to disagree, since a correct minority answer pays more than a correct majority answer.

\noindent\textbf{Prediction Markets and LLM Agents.}
Prediction markets aggregate dispersed information through prices \citep{hayek1945knowledge,wolfers2004prediction,arrow2008promise}, and the logarithmic market scoring rule provides an automated market maker that always quotes a price for every outcome \citep{hanson2003combinatorial,hanson2007lmsr}.
Concurrent work studies markets and other economic interactions among LLM agents, including information aggregation \citep{galanis2026aggregation}, wagering mechanisms for combining predictions \citep{luo2026wagering}, market making as a coordination framework \citep{gho2026marketmaking}, monoculture among LLM traders \citep{begin2026monoculture}, and economies of agents \citep{qi2026economy}.
Different from these, we use a prediction market as a means of improving LLM reasoning and as a drop-in replacement for voting and discussion.

\section{Method}
\label{sec:method}

\subsection{Problem Setup}
\label{sec:setup-problem}
We assume a question $x$ and $N$ LLM agents.
The agents sample $k$ solutions in total ($k/N$ per agent), which gives a pool of $k$ attempts, and each attempt ends in a final answer.
Let $a_1, \ldots, a_m$ be the distinct answers in the pool and let $n_j$ be the number of attempts that reach $a_j$.
Majority voting returns $\arg\max_j n_j$, so it can only be correct when the correct answer is also the most frequent one.
Our goal is to select the correct answer from the pool whenever the pool contains it, including when it is supported by a minority of the attempts.

\noindent\textbf{Preliminary: Logarithmic Market Scoring Rule.}
\label{sec:lmsr}
A prediction market over the answers $a_1, \ldots, a_m$ trades one security per answer.
One share of $a_j$ pays one chip if $a_j$ is correct and nothing otherwise, so its price, which lies between 0 and 1, can be read as the probability that the traders collectively assign to $a_j$ \citep{wolfers2004prediction}.
We use the logarithmic market scoring rule (LMSR) \citep{hanson2003combinatorial,hanson2007lmsr} as the market maker.
LMSR keeps the number of shares $q_j$ sold for each answer and quotes the prices
\begin{equation}
\label{eq:price}
    p_j = \frac{\exp(q_j / b)}{\sum_{i=1}^{m} \exp(q_i / b)},
\end{equation}
where $b$ is the liquidity parameter that controls how much a price moves per chip.
A trader who spends $c$ chips on $a_j$ receives
\begin{equation}
\label{eq:shares}
    \Delta_j(c) = b \log \frac{\exp(c / b) - 1 + p_j}{p_j}
\end{equation}
shares, after which $p_j$ rises and the prices of the other answers fall.
The number of shares in \cref{eq:shares} decreases as $p_j$ increases.
Hence, the same chip buys more shares of a cheap answer, and a correct answer that few traders believe in pays the most (derivation in \cref{app:lmsr}).

\subsection{\method{}: Our Proposed Multi-Agent Prediction Market Framework}
\label{sec:mapm}
\method{} operates in six steps, which we group into three stages: listing the answers (steps 1 to 3), sealed betting (step 4), and price-only trading with settlement (steps 5 and 6).
The overview of our method is shown in \cref{fig:method}, with a running example in which the tempting answer (11) is reached by 7 of 15 attempts and the correct answer (14) by 2.

\noindent\textbf{Step 1: Sample and Condense.}
The $N$ agents answer the question $k$ times in total ($k/N$ times each), and each agent condenses its own attempts into short solutions that keep the final answer and the steps that lead to it (details in \cref{app:details}).
Condensing the attempts lets a trader check one solution per answer within a single prompt.

\noindent\textbf{Step 2: List the Answers.}
\method{} groups the attempts by final answer and lists only the answers with $n_j \geq 2$.
Answers that appear a single time in a $k=15$ pool are likely noise, and listing them slightly lowers accuracy.\footnote{On HLE, listing every answer gives $30.1\%$ accuracy, compared with $30.5\%$ when only answers reached at least twice are listed.}
If only one answer is reached at least twice, \method{} returns it directly without opening a market.

\noindent\textbf{Step 3: Open the Market.}
\method{} uses the attempt counts as the prior of the market.
We initialize the LMSR shares to $q_j = b \log (n_j + 1)$, which by \cref{eq:price} gives the opening prices
\begin{equation*}
    p_j^{(0)} = \frac{n_j + 1}{\sum_{i} (n_i + 1)},
\end{equation*}
where the sum runs over the listed answers.
In \cref{fig:method}, the three listed answers open at $0.50$, $0.31$, and $0.19$, and one chip buys $1.91$, $2.90$, and $4.45$ shares of them, respectively.
An answer with fewer attempts is thus cheaper and pays more per chip if it is correct.

\noindent\textbf{Step 4: Round 1, Bet on the Listed Answers.}
Each agent acts as a trader with a budget of $B$ chips.
The trader's prompt contains the question, the listed answers with their current prices and the number of shares that one and five chips would buy, and one condensed solution per listed answer, written by a different model and presented with shuffled labels.
The prompt states the payoff rule and asks the trader to check each solution before trading (prompt in \cref{app:prompt}).
The trader ends its response with a belief between 0 and 100 for every answer and with zero or more buy orders that spend at most $B$ chips in total.
In this round, the bets are sealed, i.e., no agent sees what the other agents do.
Sequential decisions made in public are a known source of herding \citep{banerjee1992herd,bikhchandani1992fads}, so with sealed bets, every agent forms its first position without seeing how the other agents bet.

\noindent\textbf{Step 5: Round 2, Trade Again With the Updated Prices.}
If the first choices of the agents differ, i.e., the answer to which the agent assigns the highest belief is different, \method{} shows every agent how the prices have moved and lets it trade once more with its remaining chips.
The agents do not see each other's arguments.
We withhold the arguments on purpose, because they are the channel through which conformity acts in a discussion.
A price tells an agent that the others disagree without telling it why, so the only way for the agent to decide whether to change its position is to check the solutions again.
Later in \cref{sec:analysis}, we show that agents in \method{} abandon a correct majority less than half as often as agents in a discussion.

\noindent\textbf{Step 6: Close and Return Answer.}
The market closes after the second round, and \method{} returns the answer with the highest price.
We set $b = 10$ and $B = 10$.
With these values, a single confident agent can raise an answer from $0.19$ to $0.70$ on its own, and a second agent that disagrees can bring it most of the way back.
The chips of every agent are reset for the next question, so agents do not accumulate wealth or influence over time.
Note that no ground-truth answer is available at test time.
Hence, the payoff rule is only stated in the trader's prompt, but not used as a learning signal, which we leave as future work.

\section{Experimental Setup}
\label{sec:exp-setup}

\noindent\textbf{Models.}
We use three open-weight models as the agents: Gemma-4-31B \citep{gemma2026gemma4}, Muse-Glimmer-30B \citep{muse2026glimmer}, and Qwen3.8-27B \citep{qwen2026qwen38}.\footnote{Hereafter, we refer to them as Gemma, Muse, and Qwen, respectively.}
The three models are of similar size and come from different developers. Later in \cref{sec:analysis}, we show that using three different models performs better than using multiple instances of the same model.

\noindent\textbf{Datasets.}
We evaluate on seven benchmarks, including four open-ended and three multiple-choice benchmarks: \textbf{(1) HLE} \citep{phan2026hle}, where we use the 2,158 text-only questions, \textbf{(2) BeyondAIME} \citep{bytedance2025beyondaime}, \textbf{(3) ARC-AGI-1} \citep{chollet2019measure}, \textbf{(4) ARC-AGI-2} \citep{chollet2026arcagi2}, \textbf{(5) GPQA-Diamond} \citep{rein2024gpqa}, \textbf{(6) MMLU-Pro} \citep{wang2024mmlupro}, and \textbf{(7) SuperGPQA} \citep{du2026supergpqa}, where we use a random subset of 1,000 questions for each of the last two.
We report accuracy (\%) on all benchmarks.
Dataset statistics and licenses are in \cref{app:data}.

\begin{table*}[t]
\centering
\small
\renewcommand{\arraystretch}{1.15}
\resizebox{\textwidth}{!}{%
\begin{tabular}{l cccc ccc c}
\toprule
& \multicolumn{4}{c}{\textbf{Open-Ended}} & \multicolumn{3}{c}{\textbf{Multiple-Choice}} & \\
\cmidrule(lr){2-5} \cmidrule(lr){6-8}
\textbf{Method} & HLE & BeyondAIME & ARC-AGI-1 & ARC-AGI-2 & GPQA & MMLU-Pro & SuperGPQA & \textbf{Avg.} \\
\midrule
Task-Best Model & 21.2 & 71.2 & 61.0 & 5.9 & 85.0 & 88.4 & 65.9 & 56.9 \\
Best-of-$k$ ($k=40$) & 19.5 & 74.0 & 60.1 & 9.6 & 80.8 & 86.9 & 62.7 & 56.2 \\
Self-Consistency ($k=40$) & 23.5 & 77.0 & 74.7 & 13.2 & 85.9 & 89.1 & 66.7 & 61.4 \\
\midrule
Mixture-of-Agents & 26.8 & 80.0 & 73.3 & 10.8 & 89.4 & 89.4 & 67.0 & 62.4 \\
ReConcile & 26.2 & 80.0 & 81.1 & 16.2 & 88.4 & \textbf{89.7} & 67.3 & 64.1 \\
SelfOrg & 26.1 & 79.0 & 72.8 & 8.4 & 88.4 & 88.6 & \textbf{67.4} & 61.5 \\
\midrule
\rowcolor{blue!7}
\method{} & \textbf{30.5} & \textbf{86.0} & \textbf{89.7} & \textbf{34.7} & \textbf{89.9} & 89.0 & 65.4 & \textbf{69.3} \\
\bottomrule
\end{tabular}}
\caption{Comparison of \method{} with single-model and multi-agent baselines on seven benchmarks. \method{} achieves the best accuracy on five of the seven benchmarks and the best average. The gains are larger on open-ended benchmarks, with up to $18.5\%$ on ARC-AGI-2. We \textbf{bold} the best result in each column.}
\label{tab:main}
\end{table*}

\noindent\textbf{Baselines.}
We compare \method{} with two groups of baselines.
\begin{itemize}[nosep, wide=0pt, leftmargin=*]
    \item \textbf{Single-model methods.} \emph{Task-Best Model} answers each question once with the strongest of the three models on that benchmark. \emph{Best-of-$k$} \citep{lightman2024verify} samples $k = 40$ solutions from the same strongest model and returns the solution whose final answer has the highest log-probability under the model. \emph{Self-Consistency} \citep{wang2023selfconsistency} samples $k = 40$ solutions from the same model and returns the most frequent answer.
    \item \textbf{Multi-agent methods.} In \emph{Mixture-of-Agents (MoA)} \citep{wang2025moa}, the models refine each other's answers over three layers, and Gemma writes the final answer. In \emph{ReConcile} \citep{chen2024reconcile}, the models discuss for up to three rounds, and the final answer is a confidence-weighted vote. In \emph{SelfOrg} \citep{tastan2026selforg}, five instances of Gemma exchange their responses for up to two rounds along a communication graph that is rebuilt in every round.
\end{itemize}

\noindent\textbf{Implementation Details.}
Unless noted otherwise, we run every model at FP8 precision to save GPU memory and speed up inference. We use $N = 3$ agents and $k = 15$ attempts (five per agent) per question.
Multi-agent baselines such as MoA and ReConcile use the same three models as \method{}.
We set the temperature to $0.7$ and the maximum output length to 32,768 tokens.
Other implementation details can be found in \cref{app:details}.

\section{Results and Analysis}
\label{sec:results}

\subsection{Main Results}
\label{sec:main-results}

\noindent\textbf{\method{} Outperforms Single-Model and Multi-Agent Baselines.}
We first compare \method{} with all baselines on the seven benchmarks (\cref{tab:main}).
\method{} achieves the highest average accuracy ($69.3\%$), which is $5.2\%$ above the best baseline.
The margin is wider on the open-ended benchmarks, with absolute gains of $3.7\%$ on HLE ($26.8\% \rightarrow 30.5\%$, see the MoA row), $6.0\%$ on BeyondAIME ($80.0\% \rightarrow 86.0\%$), $8.6\%$ on ARC-AGI-1 ($81.1\% \rightarrow 89.7\%$, see the ReConcile row), and $18.5\%$ on ARC-AGI-2 ($16.2\% \rightarrow 34.7\%$).
On the multiple-choice benchmarks, \method{} is $0.5\%$ above the best baseline on GPQA-Diamond and below it on MMLU-Pro and SuperGPQA (by $0.7\%$ and $2.0\%$).
With a fixed set of options, the most frequent answer is more often the correct one on these benchmarks, which leaves few correct minority answers for the market to recover.
Later in \cref{sec:when}, we show that a small number of labeled questions is enough to predict when the market outperforms voting.

\begin{figure*}[t]
    \centering
    \includegraphics[width=\linewidth]{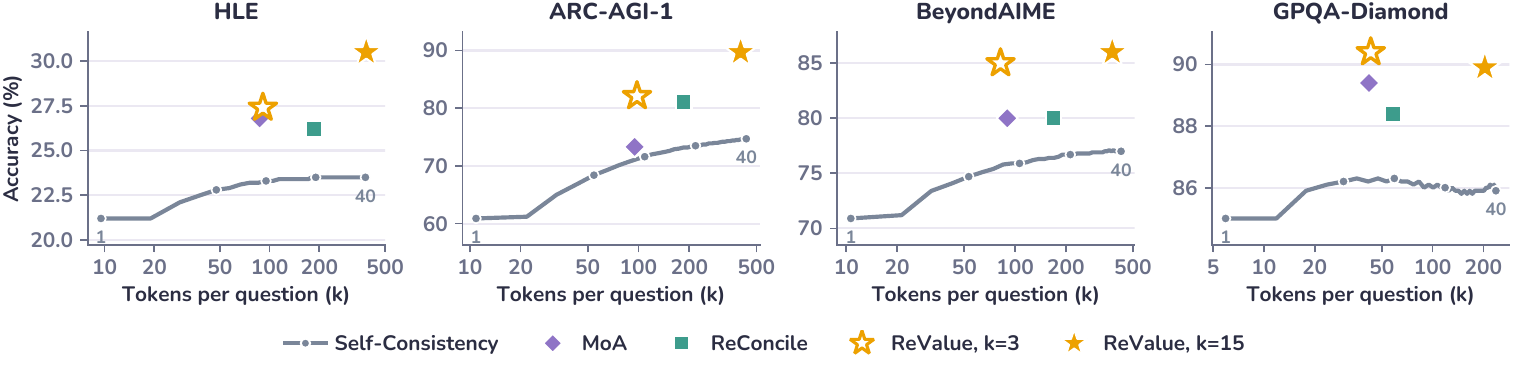}
    \vspace{-1.5em}
    \caption{Accuracy against output tokens per question (log scale). Self-Consistency with the best single model saturates within the first ten samples. \method{} with three attempts costs about as many tokens as MoA and outperforms both MoA and ReConcile on all four benchmarks.}
    \label{fig:tokens}
    \vspace{-0.5em}
\end{figure*}

\noindent\textbf{The Gains of \method{} Do Not Come From More Tokens Alone.}
\method{} with 15 attempts uses more tokens than MoA and ReConcile.
A natural follow-up question is whether its gains come from the market or from the extra computation.
To test this, we plot accuracy against output tokens per question in \cref{fig:tokens}.
From the Self-Consistency curves, we make two observations.
(1) Sampling the best model more often yields diminishing returns early.
On HLE, accuracy rises from $21.2\%$ with one sample to $23.3\%$ with ten samples, and reaches only $23.5\%$ with 40 samples and 380k tokens.
(2) At a matched budget, \method{} with 15 attempts (385k tokens) is $7.0\%$ above Self-Consistency with 40 samples on HLE.
Next, we compare \method{} with the multi-agent baselines at a comparable cost.
With a pool of three attempts, \method{} uses 91k tokens per question on HLE, against 87k for MoA and 186k for ReConcile, and reaches $27.4\%$, compared with $26.8\%$ and $26.2\%$.
The same holds on ARC-AGI-1 ($82.1\%$ versus $73.3\%$ and $81.1\%$), BeyondAIME ($85.0\%$ versus $80.0\%$ and $80.0\%$), and GPQA-Diamond ($90.4\%$ versus $89.4\%$ and $88.4\%$).
In summary, \method{} outperforms MoA and ReConcile at a cost close to MoA's, and a larger pool further improves accuracy on the three open-ended benchmarks in \cref{fig:tokens}.

\subsection{Analysis of \method{}}
\label{sec:analysis}

\begin{figure}[t]
    \centering
    \includegraphics[width=\linewidth]{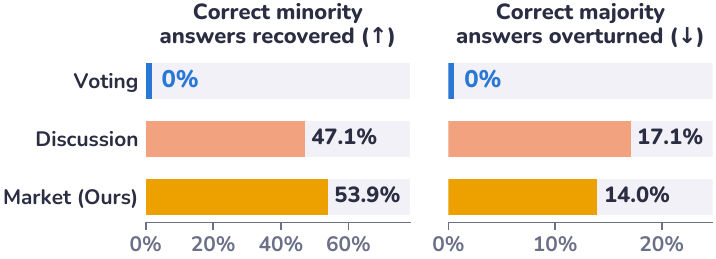}
    \caption{\method{} recovers more correct minority answers and overturns fewer correct majority answers than a discussion on HLE. Left: of the questions on which the majority is incorrect while at least two attempts are correct, the percentage each method answers correctly. Right: of the questions on which the majority is correct, the percentage each method answers incorrectly. Voting follows the majority, so both of its percentages are 0.}
    \label{fig:ledger}
\end{figure}

\noindent\textbf{\method{} Lets Agents Disagree at the Right Times.}
Having shown that \method{} outperforms the baselines, we further analyze the source of the gains on HLE.
We compare Voting, Discussion, and \method{} on the same pool of 15 attempts and split the questions by whether the majority is correct (\cref{fig:ledger}).
By construction, Voting always follows the majority, so it recovers none of the correct minority answers and overturns none of the correct majority answers.
Discussion recovers $47.1\%$ of the 306 correct minority answers but overturns $17.1\%$ of the 451 correct majority answers.
\method{} improves on both counts.
It recovers $53.9\%$ of the correct minority answers ($6.8\%$ more than Discussion) and overturns $14.0\%$ of the correct majority answers ($3.1\%$ fewer).
At the level of individual agents, an agent that initially holds the correct majority answer abandons it $15.4\%$ of the time in Discussion and $6.4\%$ of the time in \method{}.
We hypothesize that two properties of the market explain this.
First, an agent cannot read other agents' arguments, so an agent cannot be persuaded by its peers.
Second, a prediction market rewards a bet against the majority (even though only when the minority answer is correct), so an agent has a reason to make this bet and check the minority solution more carefully.
Overall, the stated incentive using our prompt is enough for agents to bet against the majority on the questions where the majority is wrong and to stay with it where it is right.

\noindent\textbf{\method{} Benefits From Model Diversity.}
So far, we have used three different models as the agents.
To see whether \method{} needs different models or whether several instances of one model perform as well, we run \method{} with Gemma only, i.e., we sample all 15 attempts from Gemma and use three instances of Gemma as the traders (\cref{tab:multi-model-ablation}).
We choose Gemma because it is the strongest of the three models on most benchmarks under 32k output budget.
Results show that using three different models improves the average accuracy by $6.6\%$ ($62.7\% \rightarrow 69.3\%$).
The gains are again on the four open-ended benchmarks, with $3.6\%$ on HLE, $7.0\%$ on BeyondAIME, $13.3\%$ on ARC-AGI-1, and $20.9\%$ on ARC-AGI-2, and all four differences are statistically significant ($p < 0.05$).
On the three multiple-choice benchmarks, the differences are not significant.
We hypothesize that instances of the same model tend to repeat the same errors \citep{kim2025correlated}, so a pool sampled from one model contains fewer correct minority answers, and traders from that model are more likely to accept the errors in the solutions they check.
Consistent with the findings of ReConcile \citep{chen2024reconcile}, these results suggest that \method{} benefits from agents that come from different models, especially on open-ended tasks.

\begin{table}[t]
\centering
\small
\setlength{\tabcolsep}{2.8pt}
\renewcommand{\arraystretch}{1.15}
\begin{tabular}{l ccc}
\toprule
\textbf{Benchmark} & \textbf{Gemma Only} & \textbf{Three Models} & $\boldsymbol{\Delta}$ \\
\midrule
HLE & 26.9 & \textbf{30.5} & $+3.6^{*}$ \\
BeyondAIME & 79.0 & \textbf{86.0} & $+7.0^{*}$ \\
ARC-AGI-1 & 76.4 & \textbf{89.7} & $+13.3^{*}$ \\
ARC-AGI-2 & 13.8 & \textbf{34.7} & $+20.9^{*}$ \\
\midrule
GPQA-Diamond & 86.4 & \textbf{89.9} & $+3.5$ \\
MMLU-Pro & 88.9 & \textbf{89.0} & $+0.1$ \\
SuperGPQA & \textbf{67.5} & 65.4 & $-2.1$ \\
\midrule
Avg. & 62.7 & \textbf{69.3} & $+6.6$ \\
\bottomrule
\end{tabular}
\caption{Using three models outperforms using a single model on all four open-ended benchmarks. $\Delta$ is the accuracy with three models minus the accuracy with Gemma only, and $^{*}$ means $p < 0.05$ in a paired test.}
\label{tab:multi-model-ablation}
\end{table}

\subsection{When Does the Market Help?}
\label{sec:when}

\begin{figure*}[t]
    \centering
    \includegraphics[width=\linewidth]{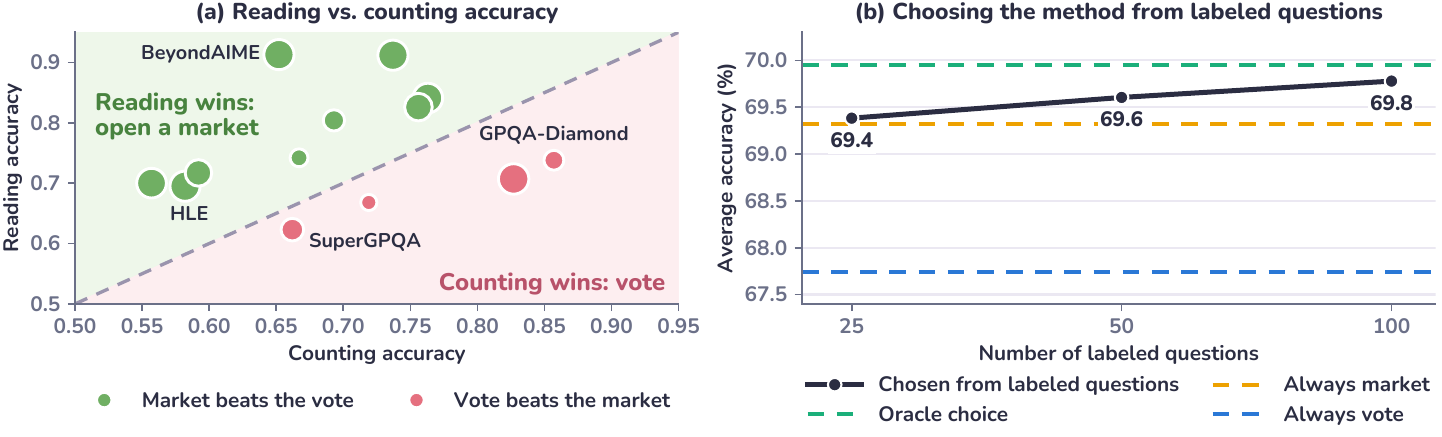}
    \vspace{-1.5em}
    \caption{(a) The sign of the difference between reading accuracy and counting accuracy predicts whether \method{} beats the vote in all 13 settings (benchmark and pool size). Above the diagonal, the agents distinguish correct from incorrect answers better than using answer frequency, and \method{} beats voting. Marker size shows the size of the accuracy difference between \method{} and the vote. (b) Average accuracy over the seven benchmarks when the method is chosen from a small number of labeled questions. With 50 labeled questions, the chosen method ($69.6\%$) is better than always opening a market ($69.3\%$), and with 100 it almost closes the gap to an oracle choice ($70.0\%$).}
    \label{fig:select}
    \vspace{-0.5em}
\end{figure*}

\noindent\textbf{Comparing Reading and Counting Accuracy Predicts Whether Market Beats Voting.}
On the same pool of 15 attempts, \method{} is above voting on the four open-ended benchmarks and matches it roughly on the three multiple-choice benchmarks.
Opening a market on every task is a reasonable default, since \method{} has the best average accuracy.
However, the question of \textit{when the market or the vote is the better aggregator for a new task} remains open.
We find that this can be predicted from two accuracies, which we define over every pair of a correct and an incorrect answer listed in the market of the same question.
\emph{Counting accuracy} is how often the correct answer of the pair is the one supported by more attempts, which is the only information that majority voting uses.
\emph{Reading accuracy} is how often an agent, after reading the condensed solutions of the listed answers, assigns a higher belief to the correct answer of the pair.
We take these beliefs from the first round of the market. Each of the three agents judges every pair, and reading accuracy is the fraction of correct judgments over all agents and pairs.
\cref{fig:select}(a) plots the two accuracies for 13 settings that vary the benchmark and the pool size (3, 15, or 30 attempts).
On HLE with 15 attempts, the agents identify the correct answer of a pair $70\%$ of the time, while the counts do so $58\%$ of the time, and this is where \method{} helps the most.
On GPQA-Diamond with 15 attempts, the counts are correct $86\%$ of the time, above the $74\%$ reading accuracy, and the vote is the better choice.
In summary, across 13 settings, \method{} beats voting when reading accuracy is higher than counting accuracy, and we can predict when to use which method by calculating and comparing these two accuracies.

\noindent\textbf{A Hundred Labeled Questions Are Sufficient to Choose Between Market and Voting.}
Next, we measure how many labeled questions this prediction needs.
We draw a small number of labeled questions at random from a benchmark, estimate the two accuracies on these questions only, and then run the method that the estimate selects, i.e., \method{} if reading accuracy is higher and the vote otherwise.
\cref{fig:select}(b) shows the resulting accuracy averaged over the seven benchmarks.
With 25 labeled questions, the chosen method reaches $69.4\%$, and its accuracy rises to $69.6\%$ with 50 and $69.8\%$ with 100.
For reference, always voting over the same pool of 15 attempts gives $67.7\%$, always opening a market gives $69.3\%$, and an oracle choice per benchmark gives $70.0\%$.
Overall, opening a market everywhere is a reasonable default, and around a hundred labeled questions are enough to decide when to use the vote when needed for further improvements.

\section{Conclusion}
\label{sec:conclusion}
We presented \method{}, a training-free framework in which LLM agents do not vote or discuss, but bet on answers in a prediction market.
\method{} rewards agents more for betting on a correct minority answer and reduces harmful conformity.
With three open-weight models on seven reasoning benchmarks, \method{} outperforms single-model and multi-agent baselines by up to $18.5\%$.
On HLE, it recovers correct minority answers that voting discards ($25.5\% \rightarrow 30.5\%$ on the same attempts), and its agents abandon a correct majority less than half as often as agents in a discussion ($6.4\%$ versus $15.4\%$).
Our analysis also shows that the market helps when agents judge solutions more accurately than the attempt counts do, and that around a hundred labeled questions are enough to predict this.
Broadly, as agents become able to find correct answers to very hard questions, the bottleneck increasingly moves from generating answers to recognizing them, and our results suggest that a prediction market is a promising way to do so.

\section*{Acknowledgment}
This work was supported by the National Science Foundation under awards DRL-2112635 and EIT-2625599, NSF-CAREER Award 1846185, and NDSEG PhD Fellowship (Air Force Office of Scientific Research under award number FA9550-25-C-B010). The views contained in this article are those of the authors and not of the funding agency.

\bibliography{custom}

@inproceedings{
wang2023selfconsistency,
title={Self-Consistency Improves Chain of Thought Reasoning in Language Models},
author={Xuezhi Wang and Jason Wei and Dale Schuurmans and Quoc V Le and Ed H. Chi and Sharan Narang and Aakanksha Chowdhery and Denny Zhou},
booktitle={The Eleventh International Conference on Learning Representations },
year={2023},
url={https://openreview.net/forum?id=1PL1NIMMrw}
}

@Article{phan2026hle,
author="{Center for AI Safety}
and Phan, Long
and Gatti, Alice
and Li, Nathaniel
and Khoja, Adam
and Kim, Ryan
and Ren, Richard
and Hausenloy, Jason
and Zhang, Oliver
and Mazeika, Mantas
and Hendrycks, Dan
and {Scale AI}
and Han, Ziwen
and Hu, Josephina
and Zhang, Hugh
and Zhang, Chen Bo Calvin
and Shaaban, Mohamed
and Ling, John
and Shi, Sean
and Choi, Michael
and Agrawal, Anish
and Chopra, Arnav
and Nattanmai, Aakaash
and McKellips, Gordon
and Cheraku, Anish
and Suhail, Asim
and Luo, Ethan
and Deng, Marvin
and Luo, Jason
and Zhang, Ashley
and Jindel, Kavin
and Paek, Jay
and Halevy, Kasper
and Baranov, Allen
and Liu, Michael
and Avadhanam, Advaith
and Zhang, David
and Cheng, Vincent
and Ma, Brad
and Fu, Evan
and Do, Liam
and Lass, Joshua
and Yang, Hubert
and Sunkari, Surya
and Bharath, Vishruth
and Ai, Violet
and Leung, James
and Agrawal, Rishit
and Zhou, Alan
and Chen, Kevin
and Kalpathi, Tejas
and Xu, Ziqi
and Wang, Gavin
and Xiao, Tyler
and Maung, Erik
and Lee, Sam
and Yang, Ryan
and Yue, Roy
and Zhao, Ben
and Yoon, Julia
and Sun, Xiangwan
and Singh, Aryan
and Peng, Clark
and Osbey, Tyler
and Wang, Taozhi
and Echeazu, Daryl
and Wu, Timothy
and Patel, Spandan
and Kulkarni, Vidhi
and Sundarapandiyan, Vijaykaarti
and Le, Andrew
and Nasim, Zafir
and Yalam, Srikar
and Kasamsetty, Ritesh
and Samal, Soham
and Sun, David
and Shah, Nihar
and Saha, Abhijeet
and Zhang, Alex
and Nguyen, Leon
and Nagumalli, Laasya
and Wang, Kaixin
and Wu, Aidan
and Telluri, Anwith
and Yue, Summer
and Wang, Alexandr
and {HLE Contributors Consortium}
and Dodonov, Dmitry
and Nguyen, Tung
and Lee, Jaeho
and Anderson, Daron
and Doroshenko, Mikhail
and Stokes, Alun Cennyth
and Mahmood, Mobeen
and Pokutnyi, Oleksandr
and Iskra, Oleg
and Wang, Jessica P.
and Levin, John-Clark
and Kazakov, Mstyslav
and Feng, Fiona
and Feng, Steven Y.
and Zhao, Haoran
and Yu, Michael
and Gangal, Varun
and Zou, Chelsea
and Wang, Zihan
and Popov, Serguei
and Gerbicz, Robert
and Galgon, Geoff
and Schmitt, Johannes
and Yeadon, Will
and Lee, Yongki
and Sauers, Scott
and Sanchez, Alvaro
and Giska, Fabian
and Roth, Marc
and Riis, S{\o}ren
and Utpala, Saiteja
and Burns, Noah
and Goshu, Gashaw M.
and Naiya, Mohinder Maheshbhai
and Agu, Chidozie
and Giboney, Zachary
and Cheatom, Antrell
and Fournier-Facio, Francesco
and Crowson, Sarah-Jane
and Finke, Lennart
and Cheng, Zerui
and Zampese, Jennifer
and Hoerr, Ryan G.
and Nandor, Mark
and Park, Hyunwoo
and Gehrunger, Tim
and Cai, Jiaqi
and McCarty, Ben
and Garretson, Alexis C.
and Taylor, Edwin
and Sileo, Damien
and Ren, Qiuyu
and Qazi, Usman
and Li, Lianghui
and Nam, Jungbae
and Wydallis, John B.
and Arkhipov, Pavel
and Shi, Jack Wei Lun
and Bacho, Aras
and Willcocks, Chris G.
and Cao, Hangrui
and Motwani, Sumeet
and de Oliveira Santos, Emily
and Veith, Johannes
and Vendrow, Edward
and Cojoc, Doru
and Zenitani, Kengo
and Robinson, Joshua
and Tang, Longke
and Li, Yuqi
and Vendrow, Joshua
and Fraga, Natanael Wildner
and Kuchkin, Vladyslav
and Maksimov, Andrey Pupasov
and Marion, Pierre
and Efremov, Denis
and Lynch, Jayson
and Liang, Kaiqu
and Mikov, Aleksandar
and Gritsevskiy, Andrew
and Guillod, Julien
and Demir, G{\"o}zdenur
and Martinez, Dakotah
and Pageler, Ben
and Zhou, Kevin
and Soori, Saeed
and Press, Ori
and Tang, Henry
and Rissone, Paolo
and Green, Sean R.
and Br{\"u}ssel, Lina
and Twayana, Moon
and Dieuleveut, Aymeric
and Imperial, Joseph Marvin
and Prabhu, Ameya
and Yang, Jinzhou
and Crispino, Nick
and Rao, Arun
and Zvonkine, Dimitri
and Loiseau, Gabriel
and Kalinin, Mikhail
and Lukas, Marco
and Manolescu, Ciprian
and Stambaugh, Nate
and Mishra, Subrata
and Hogg, Tad
and Bosio, Carlo
and Coppola, Brian P.
and Salazar, Julian
and Jin, Jaehyeok
and Sayous, Rafael
and Ivanov, Stefan
and Schwaller, Philippe
and Senthilkumar, Shaipranesh
and Bran, Andres M.
and Algaba, Andres
and Van den Houte, Kelsey
and Van Der Sypt, Lynn
and Verbeken, Brecht
and Noever, David
and Kopylov, Alexei
and Myklebust, Benjamin
and Li, Bikun
and Schut, Lisa
and Zheltonozhskii, Evgenii
and Yuan, Qiaochu
and Lim, Derek
and Stanley, Richard
and Yang, Tong
and Maar, John
and Wykowski, Julian
and Oller, Mart
and Sahu, Anmol
and Ardito, Cesare Giulio
and Hu, Yuzheng
and Kamdoum, Ariel Ghislain Kemogne
and Jin, Alvin
and Vilchis, Tobias Garcia
and Zu, Yuexuan
and Lackner, Martin
and Koppel, James
and Sun, Gongbo
and Antonenko, Daniil S.
and Chern, Steffi
and Zhao, Bingchen
and Arsene, Pierrot
and Cavanagh, Joseph M.
and Li, Daofeng
and Shen, Jiawei
and Crisostomi, Donato
and Zhang, Wenjin
and Dehghan, Ali
and Ivanov, Sergey
and Perrella, David
and Kaparov, Nurdin
and Zang, Allen
and Sucholutsky, Ilia
and Kharlamova, Arina
and Orel, Daniil
and Poritski, Vladislav
and Ben-David, Shalev
and Berger, Zachary
and Whitfill, Parker
and Foster, Michael
and Munro, Daniel
and Ho, Linh
and Sivarajan, Shankar
and Hava, Dan Bar
and Kuchkin, Aleksey
and Holmes, David
and Rodriguez-Romero, Alexandra
and Sommerhage, Frank
and Zhang, Anji
and Moat, Richard
and Schneider, Keith
and Kazibwe, Zakayo
and Clarke, Don
and Kim, Dae Hyun
and Dias, Felipe Meneguitti
and Fish, Sara
and Elser, Veit
and Kreiman, Tobias
and Vilchis, Victor Efren Guadarrama
and Klose, Immo
and Anantheswaran, Ujjwala
and Zweiger, Adam
and Rawal, Kaivalya
and Li, Jeffery
and Nguyen, Jeremy
and Daans, Nicolas
and Heidinger, Haline
and Radionov, Maksim
and Rozho{\v{n}}, V{\'a}clav
and Ginis, Vincent
and Stump, Christian
and Cohen, Niv
and Po{\'{s}}wiata, Rafa{\l}
and Tkadlec, Josef
and Goldfarb, Alan
and Wang, Chenguang
and Padlewski, Piotr
and Barzowski, Stanislaw
and Montgomery, Kyle
and Stendall, Ryan
and Tucker-Foltz, Jamie
and Stade, Jack
and Rogers, T. Ryan
and Goertzen, Tom
and Grabb, Declan
and Shukla, Abhishek
and Givr{\'e}, Alan
and Ambay, John Arnold
and Sen, Archan",
title="A benchmark of expert-level academic questions to assess AI capabilities",
journal="Nature",
year="2026",
month="Jan",
day="01",
volume="649",
number="8099",
pages="1139--1146",
issn="1476-4687",
doi="10.1038/s41586-025-09962-4",
url="https://doi.org/10.1038/s41586-025-09962-4"
}

@misc{brown2024monkeys,
      title={Large Language Monkeys: Scaling Inference Compute with Repeated Sampling}, 
      author={Bradley Brown and Jordan Juravsky and Ryan Ehrlich and Ronald Clark and Quoc V. Le and Christopher Ré and Azalia Mirhoseini},
      year={2024},
      eprint={2407.21787},
      archivePrefix={arXiv},
      primaryClass={cs.LG},
      url={https://arxiv.org/abs/2407.21787}, 
}

@InProceedings{du2024debate,
  title = 	 {Improving Factuality and Reasoning in Language Models through Multiagent Debate},
  author =       {Du, Yilun and Li, Shuang and Torralba, Antonio and Tenenbaum, Joshua B. and Mordatch, Igor},
  booktitle = 	 {Proceedings of the 41st International Conference on Machine Learning},
  pages = 	 {11733--11763},
  year = 	 {2024},
  editor = 	 {Salakhutdinov, Ruslan and Kolter, Zico and Heller, Katherine and Weller, Adrian and Oliver, Nuria and Scarlett, Jonathan and Berkenkamp, Felix},
  volume = 	 {235},
  series = 	 {Proceedings of Machine Learning Research},
  month = 	 {21--27 Jul},
  publisher =    {PMLR},
  url = 	 {https://proceedings.mlr.press/v235/du24e.html}
}

@inproceedings{weng2025conformity,
 author = {Weng, Zhiyuan and Chen, Guikun and Wang, Wenguan},
 booktitle = {International Conference on Learning Representations},
 editor = {Y. Yue and A. Garg and N. Peng and F. Sha and R. Yu},
 pages = {11022--11060},
 title = {Do as We Do, Not as You Think: the Conformity of Large Language Models},
 url = {https://proceedings.iclr.cc/paper_files/paper/2025/file/1da9ca7e9cef4b1af63913f05d1630a4-Paper-Conference.pdf},
 volume = {2025},
 year = {2025}
}

@article{hanson2003combinatorial, title={Combinatorial Information Market Design}, volume={5}, ISSN={1572-9419}, url={http://dx.doi.org/10.1023/A:1022058209073}, DOI={10.1023/a:1022058209073}, number={1}, journal={Information Systems Frontiers}, publisher={Springer Science and Business Media LLC}, author={Hanson, Robin}, year={2003}, month=Jan, pages={107--119} }

@misc{chollet2026arcagi2,
      title={ARC-AGI-2: A New Challenge for Frontier AI Reasoning Systems}, 
      author={Francois Chollet and Mike Knoop and Gregory Kamradt and Bryan Landers and Henry Pinkard},
      year={2026},
      eprint={2505.11831},
      archivePrefix={arXiv},
      primaryClass={cs.AI},
      url={https://arxiv.org/abs/2505.11831}, 
}

@misc{chollet2019measure,
      title={On the Measure of Intelligence}, 
      author={François Chollet},
      year={2019},
      eprint={1911.01547},
      archivePrefix={arXiv},
      primaryClass={cs.AI},
      url={https://arxiv.org/abs/1911.01547}, 
}

@inproceedings{
rein2024gpqa,
title={{GPQA}: A Graduate-Level Google-Proof Q\&A Benchmark},
author={David Rein and Betty Li Hou and Asa Cooper Stickland and Jackson Petty and Richard Yuanzhe Pang and Julien Dirani and Julian Michael and Samuel R. Bowman},
booktitle={First Conference on Language Modeling},
year={2024},
url={https://openreview.net/forum?id=Ti67584b98}
}

@inproceedings{wang2024mmlupro,
 author = {Wang, Yubo and Ma, Xueguang and Zhang, Ge and Ni, Yuansheng and Chandra, Abhranil and Guo, Shiguang and Ren, Weiming and Arulraj, Aaran and He, Xuan and Jiang, Ziyan and Li, Tianle and Ku, Max and Wang, Kai and Zhuang, Alex and Fan, Rongqi and Yue, Xiang and Chen, Wenhu},
 booktitle = {Advances in Neural Information Processing Systems},
 doi = {10.52202/079017-3018},
 editor = {A. Globerson and L. Mackey and D. Belgrave and A. Fan and U. Paquet and J. Tomczak and C. Zhang},
 pages = {95266--95290},
 publisher = {Curran Associates, Inc.},
 title = {MMLU-Pro: A More Robust and Challenging Multi-Task Language Understanding Benchmark},
 url = {https://proceedings.neurips.cc/paper_files/paper/2024/file/ad236edc564f3e3156e1b2feafb99a24-Paper-Datasets_and_Benchmarks_Track.pdf},
 volume = {37},
 year = {2024}
}

@inproceedings{
du2026supergpqa,
title={Super{GPQA}: Scaling {LLM} Evaluation across 285 Graduate Disciplines},
author={Xeron Du and Yifan Yao and Kaijing Ma and Bingli Wang and Tianyu Zheng and King Zhu and Minghao Liu and Yiming Liang and Xiaolong Jin and Zhenlin Wei and Chujie Zheng and Kaixin Deng and Shuyue Guo and Shian Jia and Sichao Jiang and Yiyan Liao and Rui Li and Qinrui Li and Sirun Li and Yizhi LI and Yunwen Li and dehua ma and Yuansheng Ni and Haoran Que and Qiyao Wang and Zhoufutu Wen and Siwei Wu and Tianshun Xing and 许明 and Zhenzhu Yang and Zekun Moore Wang and Junting Zhou and yuelin bai and Xingyuan Bu and chenglin cai and Liang Chen and Yifan Chen and Cheng Chengtuo and Tianhao Cheng and Keyi Ding and Siming Huang and HUANG YUN and Yaoru Li and Yizhe Li and Zhaoqun Li and Tianhao Liang and Chengdong Lin and Hongquan Lin and Yinghao Ma and Z.Y. Peng and Zifan Peng and Qige Qi and Shi Qiu and Xingwei Qu and Shanghaoran Quan and Yizhou Tan and Zili Wang and 王晨清 and Hao Wang and Yiya Wang and Yubo Wang and Jiajun Xu and Kexin Yang and Ruibin Yuan and Yuanhao Yue and Tianyang Zhan and Chun Zhang and Jinyang Zhang and Xiyue Zhang and Owen Xingjian Zhang and Yue Zhang and Yongchi Zhao and Xiangyu Zheng and ChenghuaZhong and Yang Gao and Zhoujun Li and Dayiheng Liu and Qian Liu and Tianyu Liu and Shiwen Ni and Junran Peng and Yujia Qin and Wenbo Su and Guoyin Wang and Shi Wang and Jian Yang and Min Yang and Meng Cao and Xiang Yue and Zhaoxiang Zhang and Wangchunshu Zhou and Jiaheng Liu and Qunshu Lin and Wenhao Huang and Ge Zhang},
booktitle={The Thirty-ninth Annual Conference on Neural Information Processing Systems Datasets and Benchmarks Track},
year={2025},
url={https://openreview.net/forum?id=6WgflzYQpf}
}

@inproceedings{wang2025moa,
 author = {Wang, Junlin and Wang, Jue and Athiwaratkun, Ben and Zhang, Ce and Zou, James Y},
 booktitle = {International Conference on Learning Representations},
 editor = {Y. Yue and A. Garg and N. Peng and F. Sha and R. Yu},
 pages = {33944--33963},
 title = {Mixture-of-Agents Enhances Large Language Model Capabilities},
 url = {https://proceedings.iclr.cc/paper_files/paper/2025/file/5434be94e82c54327bb9dcaf7fca52b6-Paper-Conference.pdf},
 volume = {2025},
 year = {2025}
}

@inproceedings{chen2024reconcile,
    title = "{R}e{C}oncile: Round-Table Conference Improves Reasoning via Consensus among Diverse {LLM}s",
    author = "Chen, Justin  and
      Saha, Swarnadeep  and
      Bansal, Mohit",
    editor = "Ku, Lun-Wei  and
      Martins, Andre  and
      Srikumar, Vivek",
    booktitle = "Proceedings of the 62nd Annual Meeting of the {A}ssociation for {C}omputational {L}inguistics (Volume 1: Long Papers)",
    month = aug,
    year = "2024",
    address = "Bangkok, Thailand",
    publisher = "Association for Computational Linguistics",
    url = "https://aclanthology.org/2024.acl-long.381/",
    doi = "10.18653/v1/2024.acl-long.381",
    pages = "7066--7085"
}

@misc{bytedance2025beyondaime,
  author       = {{ByteDance-Seed}},
  title        = {BeyondAIME: Advancing Math Reasoning Evaluation Beyond High School Olympiads},
  year         = {2025},
  publisher    = {Hugging Face},
  journal      = {Hugging Face repository},
  url          = {https://huggingface.co/datasets/ByteDance-Seed/BeyondAIME},
}

@misc{gemma2026gemma4,
      title={Gemma 4 Technical Report}, 
      author={{Gemma Team} and Sherif El Abd and Vaibhav Aggarwal and Robin Algayres and Alek Andreev and Olivier Bachem and Ian Ballantyne and Cormac Brick and Victor Cărbune and Michelle Casbon and Mayank Chaturvedi and Aditya Chawla and Victor Cotruta and Alice Coucke and Phil Culliton and Robert Dadashi and Lucas Dixon and Mohamed Elhawaty and Utku Evci and Clément Farabet and Johan Ferret and Filippo Galgani and Sertan Girgin and Jean-Bastien Grill and Maarten Grootendorst and Jiaxian Guo and Cassidy Hardin and Yanzhang He and Steven M. Hernandez and Omri Homburger and Léonard Hussenot and Juyeong Ji and Armand Joulin and Aishwarya Kamath and Parnian Kassraie and Olivier Lacombe and Preethi Lahoti and Gaël Liu and Gus Martins and Luciano Martins and Tatiana Matejovicova and Ramona Merhej and Nikola Momchev and Sneha Mondal and Ryan Mullins and Sindhu Raghuram Panyam and Shreya Pathak and Sarah Perrin and André Susano Pinto and Etienne Pot and Angéline Pouget and Alexandre Ramé and Sabela Ramos and Douglas Reid and David Rim and Morgane Rivière and Karsten Roth and Louis Rouillard and Omar Sanseviero and Pier Giuseppe Sessa and Shane Settle and Danila Sinopalnikov and Sara Smoot and Piotr Stanczyk and Andreas Steiner and Lawrence Stewart and Ilya Tolstikhin and Michael Tschannen and Anton Tsitsulin and Nino Vieillard and Renjie Wu and Pingmei Xu and Haichuan Yang and Edouard Yvinec and Biao Zhang and Li Zhang and Joe Zou and Nicolas Aagnes and Abdelrahman Abdelhamed and Jakub Adamek and Shivani Agrawal and Shubham Agrawal and Ibrahim Alabdulmohsin and Jean Baptiste Alayrac and Uri Alon and Chandramouli Amarnath and Ankesh Anand and Chrysovalantis Anastasiou and Setareh Ariafar and François-Xavier Aubet and Kyriakos Axiotis and Federico Barbero and Joelle Barral and Alexei Bendebury and Urs Bergmann and Stanley Bileschi and Kat Black and Mathieu Blondel and Sebastian Borgeaud and Arthur Bražinskas and Ryan Burnell and Robert Busa-Fekete and Mu Cai and Daniele Calandriello and Glenn Cameron and Charlotte Caucheteux and Rahma Chaabouni and Garima Chadha and Jetha Chan and Blake Jianhang Chen and Jesse Chen and Lin Chen and Xu Chen and Derek Cheng and Tzu-hsiang Chien and Nikolai Chinaev and Yi Chou and Zhaohui Chu and Benjamin Coleman and Pooja Consul and Sam Conway-Rahman and Scott Crowell and Dylan Cutler and Vivek Dani and Samira Daruki and Anil Das and Daniel Deutsch and Nishanth Dikkala and Li Ding and Qiuhan Ding and Shenil Dodhia and Konstantin Donhauser and Tulsee Doshi and Anca Dragan and Alex Druinsky and Sahil Dua and Zoltan Egyed and Danielle Eisenbud and Daniel Eppens and Cindy Fan and Bahare Fatemi and Yassir Fathullah and Vlad Feinberg and Milen Ferev and Sebastian Flennerhag and Takumi Fujimoto and João Gabriel Oliveira and Isaac Galatzer-Levy and João Gante and Simon Geisler and Soham Ghosal and Antonious M. Girgis and Tamara von Glehn and Alec Go and Alhaad Gokhale and Alex Grills and Yiming Gu and Mayank Gupta and Pramod Gupta and Guru Guruganesh and Raia Hadsell and Hamza Harkous and Jitendra Harlalka and Demis Hassabis and Anja Hauth and Joe Heyward and Arian Hosseini and Chih-Yang Hsia and I-Hung Hsu and Xiaopeng Huang and Yangsibo Huang and Kevin Hui and Adrian Hutter and Te I and Fotis Iliopoulos and Advait Jain and Ganesh Jawahar and Ziwei Ji and Qilin Jin and Melvin Johnson and Kandarp Joshi and Arun Kandoor and Wang-Cheng Kang and Koray Kavukcuoglu and Mehran Kazemi and Kathleen Kenealy and Amr Khalifa and Phoebe Kirk and Ivan Korotkov and Suraj Kothawade and Vitaly Kovalev and Neel Kovelamudi and Adam Kraft and Ravin Kumar and Vivek Kumar and Harish Kuppam and Justin Lannin and Chen-Yu Lee and Seungji Lee and Dmitry Lepikhin and Alon Levkovitch and Dongdong Li and Qiujia Li and Valentin Liévin and Ethan Lin and Ziqian Lin and Casper Liu and Tianlin Liu and Tianqi Liu and Xin Liu and Ivan Lobov and Mayank Lunayach and Min Ma and Gagan Madan and Andrii Maksai and Eric Malmi and Michal Matuszak and Daniel McDuff and Gaurav Menghani and Maciej Mikuła and Daniil Mirylenka and Karolis Misiunas and Vedant Misra and Andreea Mitran and Kareem Mohamed and Maksim Mukha and Eric Noland and James O'Donnell and Brendan O'Donoghue and Kate Olszewska and Bernett Orlando and Wanqiong Pan and Rina Panigrahy and Unnati Parekh and Nicolas Perez-Nieves and Chunjong Park and Eric Paskie and Liqian Peng and Bryce Petrini and Slav Petrov and Jonas Pfeiffer and Bilal Piot and Martyna Plomecka and Siim Poder and Octavio Ponce and Arijit Pramanik and David Racz and Anish Rajan and Michelle Ramanovich and Anand Rao and Marvin Ritter and Vitor Rodrigues and Evan Rosen and Mikołaj Rybiński and Noveen Sachdeva and Michaël E. Sander and Rohit Sathyanarayana and Sagar Savla and Samuel Schmidgall and Tal Schuster and George Scrivener and Benoit Seguin and Andrew Sellergren and Aliaksei Severyn and Izhak Shafran and Dhruv Shah and Bobak Shahriari and Yuan Shangguan and Ashish Shenoy and Pradeep Shenoy and Rakesh Shivanna and Pauline Sho and Lucas Spangher and Wojciech Stokowiec and Tim Strother and Yao Su and Yinghao Sun and Mukund Sundararajan and Andrea Tacchetti and Mor Hazan Taege and Pouya Tafti and Jean Tarbouriech and Chetan Tekur and Shantanu Thakoor and Rahul Thapa and Madeleine Traverse and Lenart Treven and Tao Tu and Chien Te Tung and Çağlar Ünlü and Petar Veličković and Malini Pooni Venkat and Sagar Gubbi Venkatesh and Vidya Venkiteswaran and Francesco Visin and Alex Vitvitskyi and Kiran Vodrahalli and Weiyi Wang and Xin Wang and Tris Warkentin and Jan Wassenberg and John Wieting and Cindy Wu and Lechao Xiao and Hao Xu and Yuhui Xu and Fuzhao Xue and Arun Yadav and Jun Yan and Antoine Yang and Lin Yang and Ming-Hsuan Yang and Ziyu Ying and Jae Hyeon Yoo and Morteza Zadimoghaddam and Sajjad Zafar and Fred Zhang and Jiageng Zhang and Jianyi Zhang and Xiaofan Zhang and Chao Zhao and David Zhou and Chen Zou},
      year={2026},
      eprint={2607.02770},
      archivePrefix={arXiv},
      primaryClass={cs.CL},
      url={https://arxiv.org/abs/2607.02770}, 
}

@misc{qwen2026qwen38,
    title = {{Qwen3.8-Max}: A New Bar for Coding and Cowork},
    url = {https://qwen.ai/blog?id=qwen3.8},
    author = {{Qwen Team}},
    month = {August},
    year = {2026}
}

@misc{muse2026glimmer,
      title={Muse Glimmer 30B: An On-Device Agentic Model}, 
      author={Arash Ebrahim Abtahizadeh and Muna Aghamelu and Adil Ahmed and Juan C. Angeles Acuna and Alexis Audran-Reiss and Asaf Avrahamy and Yoram Bachrach and Can Balioglu and Amar Budhiraja and Onur Çelebi and Gaurav Chaurasia and Joy Chen and Lynn Cherif and Lucia Cipolina-Kun and Gal Cohen and Timothée Darcet and Beto de Paola and Digant Desai and Sam Devlin and Derek Dunfield and Ivan Evtimov and Maryam Fazel-Zarandi and Rob Fergus and Jean-Christophe Gagnon-Audet and Grant Gardner and Bhavul Gauri and Paris Giampouras and Sujan Kumar Gonugondla and Antoine Grosnit and Young Han and Michael Hassid and Monuril Islam and Masoud Jalili Sabet and Songhao Jia and Narine Kokhlikyan and Svetlana Kurtsman and Sandra Lefdal and Chee Hau Leow and Noam Levi and Mike Lewis and Sanae Lotfi and Xiyang Luo and Despoina Magka and Saeed Mahloujifar and Neal Mangaokar and Ishita Mediratta and Alexander H. Miller and Hela Momand and Saba Nazir and Kelvin Niu and Mattia Opper and Parth Pathak and Alberto Pepe and Danielle Pintz and Mikhail Plekhanov and Sidhartha Reddy Potu and Anton Protopopov and Shengyi Qian and Shashank Rajput and Joseph Rocca and Scott Roy and Luca Sbordone and Amin Shakeri and Tatiana Shavrina and Michael Shvartsman and Ruan Silva and Anya Sims and Eric Michael Smith and Hugo Touvron and Mabel Ubong and Isabel Urrego and Yanzheng Xiang and Zhiyuan Yao and Alex Yarmula and He Ye and Jade Yu and Luke Zettlemoyer and Arman Zharmagambetov and Perpetua Fathima Ahlijah and Tremo Ahmed and Enrique Alfonseca and Pedram Bashiri and Nikolay Bashlykov and Amine Benhalloum and Aaron Berman and Rohith Bhatia and Siddharth Bhattacharya and Prashant Bhende and Chloe Bi and Shuchao Bi and Clement Anthonioz Blanc and Allen Bolourchi and Iva Simon-Bubalo and Pere-Lluís Huguet Cabot and Andrea Caciolai and Erica Cai and Xiang Tony Cao and Yue Cao and Andrew Caples and Jinzhao Chang and Lele Chen and Moya Chen and Weijie Chen and Wenhu Chen and Xiaobai Chen and Yinyin Chen and Zhengxing Chen and Wei Cheng and Pavel Chikulaev and Edward Chou and Sy Choudhury and Brian Clerkin and Marta R. Costa-jussà and Hanjun Dai and Curtis Davis and Myra Deng and Tiffany Siqi Deng and Dujian Ding and Hantian Ding and Shuangrui Ding and Jesse Dodge and Carl Domond and Shweta Doshi and Shirin Eghtesadi and Faith Eischen and Athyu Eleti and Jordi Armengol-Estape and Alex Fabbri and Han Fang and Paula Farani and Aiman Farooq and Darius Feher and Christoph Feichtenhofer and Amanda Felix and Romain Froger and Carl Chengyan Fu and Sean Gahagan and Yifan Gao and Itai Gat and Jannes Gladrow and Akashdeep Goel and Ahuva Goldstand and Bo He and David Heineman and Dylan Herman and Irene Hjelt and Joonas Hjelt and Alexander Holz and Rui Hou and Annie Hu and Yuan-Ting Hu and Bernie Huang and Jing Huang and Kun Huang and Ashley Hunter and Srinivasan Iyer and Somya Jain and Bei Jia and Michael Jiang and Song Jiang and Wenwen Jiang and Lin Jin and Jacob Kahn and Melanie Kambadur and Yingxin Kang and Justine Kao and Stephane Kasriel and Hossein Kavianihamedani and Madian Khabsa and Ameya Khandekar and Yash Khare and Gefen Kohavi and Kavya Kopparapu and Praveen Krishnan and Venu Kuchibhotla and Ananya Kumar and Leona Lan and Jack Lanchantin and Hunter Lang and Nikolay Pavlovich Laptev and Yuanzhi Li and Yunlu Li and Asad Liaqat and Johnson Lin and Runwei Lin and Zhichao Lin and Shaun Lindsay and Yaron Lipman and Frederick Liu and Mengchen Liu and Qiang Liu and Yinghai Lu and Yujie Lu and Christopher Luc and Faye Ma and Pingchuan Ma and Tengyu Ma and Wufei Ma and Xiaodong Ma and Damir Maksyutov and Josh Malone and Udeep Manchanda and Thomas Mann and Kalyani Marathe and Akhil Mathur and Roberto-Rafael Maura-Rivero and Ruslan Mavlyutov and Thomas Mesnard and Gregoire Mialon and Julian Michael and Sagar Miglani and Todor Mihaylov and Naureen Mitha and Archi Mitra and Leo Mok and Naila Murray and Muthukumaravel Muthuraman and Mergen Nachin and Nese Demir Nalci and Saaketh Narayan and Alyssa Newcomb and Peter Ney and Joycelyn Ng and Devin Norder and Maxwell Nye and Rajvardhan Oak and Cody Ohlsen and Artidoro Pagnoni and Yi Pan and Nilesh Pandey and Guan Pang and Richard Yuanzhe Pang and Mahesh Pasupuleti and Parth Patel and Yash Patel and Vladan Petrovic and Leslie St. Pierre and Norman Ponte and Yundi Qian and Zengyi Qin and Jack Rae and Ramya Raghavendra and Emmanuel Ramirez and Nikhila Ravi and Hongyu Ren and Riandy Riandy and Harrison Rudolph and Kalyan Saladi and Eduardo Sánchez and Karthik Abinav Sankararaman and Alan Schelten and Thomas Scialom and Aman Shankar and Paresh Shenoy and Alana Shine and Hamid Shojanazeri and Mitesh Kumar Singh and Pawan Sisodiya and Ali Sol and Sten Sootla and DiJia Su and Suraj Subramanian and Brian Sun and Tony Sun and Zhiqing Sun and Natacha Supper and Jason Talpalar and Ellen Xiaoqing Tan and Liang Tan and Buğra Tekin and Jean-Christophe Testud and Parth Thakkar and Joseph Tighe and Ty Toledano and T Tse and Igor Tufanov and Alex Vaughan and Josh Walters and Alex Wang and Bethany Wang and Meng Wang and Rocky Wang and Weiyue Wang and Xiaolan Wang and Xin Wang and Zijian Wang and Bram Wasti and Quentin Wellens and Yeming Wen and Mary Williamson and Yuncheng Wu and Fei Xia and Tian Xie and Anlu Xing and David Xu and Jacob Xu and Puxin Xu and Zheng Xu and Shen Yan and Megan Yang and Yining Yang and Nick Yannopoulos and Kevin Yao and Michihiro Yasunaga and Haoxuan You and Michael You and Dingli Yu and Tianhe Yu and Yue Yu and Summer Yue and Xiang Yue and Shuwei Zeng and Hanwen Zha and Chen Zhang and Fred Zhang and Hongming Zhang and Kaiyu Zhang and Meng Zhang and Mingyang Zhang and Yi Zhang and Shengjia Zhao and Chao Zhou and Claire Zhou and Shuyan Zhou and Yanjun Zhou and Yaxuan Zhou and Jiacheng Zhu and Rosalie Zhu and Yun Zhu},
      year={2026},
      eprint={2610.24628},
      archivePrefix={arXiv},
      primaryClass={cs.CL},
      url={https://arxiv.org/abs/2610.24628}, 
}

@misc{begin2026monoculture,
      title={Preference Optimization Drives Monoculture in LLM Prediction Markets}, 
      author={James Begin and Brendan Gho and Suman Muppavarapu and Tyson Tsay and Atharva Mohan and Afnan Shaik and Ruizhe Li and Vasu Sharma and Archana Vaidheeswaran},
      year={2026},
      eprint={2606.26583},
      archivePrefix={arXiv},
      primaryClass={cs.CE},
      url={https://arxiv.org/abs/2606.26583}, 
}

@inproceedings{tastan2026selforg,
 author = {Tastan, Nurbek and Horv\'{a}th, Samuel and Nandakumar, Karthik},
 booktitle = {International Conference on Learning Representations},
 editor = {C. Vondrick and B. Hariharan and C. Raffel and L. Pinto and D. Yang and A. Faust},
 pages = {40242--40271},
 title = {Stochastic Self-Organization in Multi-Agent Systems},
 url = {https://proceedings.iclr.cc/paper_files/paper/2026/file/43833a8a514392cb19ca09b52cf4b5b7-Paper-Conference.pdf},
 volume = {2026},
 year = {2026}
}

@misc{galanis2026aggregation,
      title={Information Aggregation with AI Agents}, 
      author={Spyros Galanis},
      year={2026},
      eprint={2604.20050},
      archivePrefix={arXiv},
      primaryClass={econ.GN},
      url={https://arxiv.org/abs/2604.20050}, 
}

@misc{luo2026wagering,
      title={Decentralized Aggregation of LLM Predictions via Wagering Mechanisms}, 
      author={Yuhong Luo and David M. Pennock and Xintong Wang},
      year={2026},
      eprint={2607.04389},
      archivePrefix={arXiv},
      primaryClass={cs.AI},
      url={https://arxiv.org/abs/2607.04389}, 
}

@misc{gho2026marketmaking,
      title={From Competition to Coordination: Market Making as a Scalable Framework for Safe and Aligned Multi-Agent LLM Systems}, 
      author={Brendan Gho and Suman Muppavarapu and Afnan Shaik and Tyson Tsay and Atharva Mohan and James Begin and Kevin Zhu and Archana Vaidheeswaran and Vasu Sharma},
      year={2026},
      eprint={2511.17621},
      archivePrefix={arXiv},
      primaryClass={cs.MA},
      url={https://arxiv.org/abs/2511.17621}, 
}

@misc{qi2026economy,
      title={Economy of Minds: Emerging Multi-Agent Intelligence with Economic Interactions}, 
      author={Zhenting Qi and Huangyuan Su and Ao Qu and Chenyu Wang and Yu Yao and Han Zheng and Kushal Chattopadhyay and Guowei Xu and Zihan Wang and Weirui Ye and Vijay Janapa Reddi and Ju Li and Paul Pu Liang and Himabindu Lakkaraju and Sham Kakade and Yilun Du},
      year={2026},
      eprint={2606.02859},
      archivePrefix={arXiv},
      primaryClass={cs.CL},
      url={https://arxiv.org/abs/2606.02859}, 
}

@article{hanson2007lmsr,
  title={Logarithmic Market Scoring Rules for Modular Combinatorial Information Aggregation},
  author={Hanson, Robin},
  journal={The Journal of Prediction Markets},
  volume={1},
  number={1},
  pages={3--15},
  year={2007},
  url={http://dx.doi.org/10.5750/jpm.v1i1.417}
}

@article{wolfers2004prediction, title={Prediction Markets}, volume={18}, ISSN={0895-3309}, url={http://dx.doi.org/10.1257/0895330041371321}, DOI={10.1257/0895330041371321}, number={2}, journal={Journal of Economic Perspectives}, publisher={American Economic Association}, author={Wolfers, Justin and Zitzewitz, Eric}, year={2004}, month=May, pages={107--126} }

@article{arrow2008promise, title={The Promise of Prediction Markets}, volume={320}, ISSN={1095-9203}, url={http://dx.doi.org/10.1126/science.1157679}, DOI={10.1126/science.1157679}, number={5878}, journal={Science}, publisher={American Association for the Advancement of Science (AAAS)}, author={Arrow, Kenneth J. and Forsythe, Robert and Gorham, Michael and Hahn, Robert and Hanson, Robin and Ledyard, John O. and Levmore, Saul and Litan, Robert and Milgrom, Paul and Nelson, Forrest D. and Neumann, George R. and Ottaviani, Marco and Schelling, Thomas C. and Shiller, Robert J. and Smith, Vernon L. and Snowberg, Erik and Sunstein, Cass R. and Tetlock, Paul C. and Tetlock, Philip E. and Varian, Hal R. and Wolfers, Justin and Zitzewitz, Eric}, year={2008}, month=May, pages={877--878} }

@article{hayek1945knowledge,
  title={The Use of Knowledge in Society},
  author={Hayek, F. A.},
  journal={The American Economic Review},
  volume={35},
  number={4},
  pages={519--530},
  year={1945},
  url={https://www.jstor.org/stable/1809376}
}

@article{galton1907vox, title={Vox Populi}, volume={75}, ISSN={1476-4687}, url={http://dx.doi.org/10.1038/075450a0}, DOI={10.1038/075450a0}, number={1949}, journal={Nature}, publisher={Springer Science and Business Media LLC}, author={Galton, Francis}, year={1907}, month=Mar, pages={450--451} }

@article{prelec2017solution, title={A solution to the single-question crowd wisdom problem}, volume={541}, ISSN={1476-4687}, url={http://dx.doi.org/10.1038/nature21054}, DOI={10.1038/nature21054}, number={7638}, journal={Nature}, publisher={Springer Science and Business Media LLC}, author={Prelec, Dražen and Seung, H. Sebastian and McCoy, John}, year={2017}, month=Jan, pages={532--535} }

@inproceedings{liang2024divergent,
    title = "Encouraging Divergent Thinking in Large Language Models through Multi-Agent Debate",
    author = "Liang, Tian  and
      He, Zhiwei  and
      Jiao, Wenxiang  and
      Wang, Xing  and
      Wang, Yan  and
      Wang, Rui  and
      Yang, Yujiu  and
      Shi, Shuming  and
      Tu, Zhaopeng",
    editor = "Al-Onaizan, Yaser  and
      Bansal, Mohit  and
      Chen, Yun-Nung",
    booktitle = "Proceedings of the 2024 Conference on Empirical Methods in Natural Language Processing",
    month = nov,
    year = "2024",
    address = "Miami, Florida, USA",
    publisher = "Association for Computational Linguistics",
    url = "https://aclanthology.org/2024.emnlp-main.992/",
    doi = "10.18653/v1/2024.emnlp-main.992",
    pages = "17889--17904"
}

@inproceedings{choi2025debatevote,
 author = {Choi, Hyeong Kyu and Zhu, Jerry and Li, Sharon},
 booktitle = {Advances in Neural Information Processing Systems},
 doi = {10.52202/085713-3405},
 editor = {D. Belgrave and C. Zhang and H. Lin and R. Pascanu and P. Koniusz and M. Ghassemi and N. Chen},
 pages = {101732--101764},
 publisher = {Curran Associates, Inc.},
 title = {Debate or Vote: Which Yields Better Decisions in Multi-Agent Large Language Models?},
 url = {https://proceedings.neurips.cc/paper_files/paper/2025/file/934252acd87f254d5d4672fbde283bd2-Paper-Conference.pdf},
 volume = {38, Main Conference},
 year = {2025}
}

@inproceedings{chen2024morecalls,
 author = {Chen, Lingjiao and Davis, Jared and Hanin, Boris and Bailis, Peter and Stoica, Ion and Zaharia, Matei and Zou, James},
 booktitle = {Advances in Neural Information Processing Systems},
 doi = {10.52202/079017-1455},
 editor = {A. Globerson and L. Mackey and D. Belgrave and A. Fan and U. Paquet and J. Tomczak and C. Zhang},
 pages = {45767--45790},
 publisher = {Curran Associates, Inc.},
 title = {Are More LLM Calls All You Need? Towards the Scaling Properties of Compound AI Systems},
 url = {https://proceedings.neurips.cc/paper_files/paper/2024/file/51173cf34c5faac9796a47dc2fdd3a71-Paper-Conference.pdf},
 volume = {37},
 year = {2024}
}

@misc{zhao2025majority,
      title={The Majority is not always right: RL training for solution aggregation}, 
      author={Wenting Zhao and Pranjal Aggarwal and Swarnadeep Saha and Asli Celikyilmaz and Jason Weston and Ilia Kulikov},
      year={2025},
      eprint={2509.06870},
      archivePrefix={arXiv},
      primaryClass={cs.CL},
      url={https://arxiv.org/abs/2509.06870}, 
}

@InProceedings{ai2026beyond,
  title = 	 {Beyond Majority Voting: {LLM} Aggregation by Leveraging Higher-Order Information},
  author =       {Ai, Rui and Pan, Yuqi and Simchi-Levi, David and Tambe, Milind and Xu, Haifeng},
  booktitle = 	 {Proceedings of the 43rd International Conference on Machine Learning},
  pages = 	 {1311--1340},
  year = 	 {2026},
  editor = 	 {Zhang, Tong and Dudik, Miroslav and Jaggi, Martin and Agarwal, Alekh and Li, Sharon and Schuurmans, Dale and Zhu, Jerry and Berkenkamp, Felix and Dong, Hanze and Bietti, Alberto},
  volume = 	 {306},
  series = 	 {Proceedings of Machine Learning Research},
  month = 	 {06--11 Jul},
  publisher =    {PMLR},
  url = 	 {https://proceedings.mlr.press/v306/ai26d.html}
}

@inproceedings{zhu2025conformity,
    title = "Conformity in Large Language Models",
    author = "Zhu, Xiaochen  and
      Zhang, Caiqi  and
      Stafford, Tom  and
      Collier, Nigel  and
      Vlachos, Andreas",
    editor = "Che, Wanxiang  and
      Nabende, Joyce  and
      Shutova, Ekaterina  and
      Pilehvar, Mohammad Taher",
    booktitle = "Proceedings of the 63rd Annual Meeting of the {A}ssociation for {C}omputational {L}inguistics (Volume 1: Long Papers)",
    month = jul,
    year = "2025",
    address = "Vienna, Austria",
    publisher = "Association for Computational Linguistics",
    url = "https://aclanthology.org/2025.acl-long.195/",
    doi = "10.18653/v1/2025.acl-long.195",
    pages = "3854--3872",
    ISBN = "979-8-89176-251-0"
}

@article{asch1956studies, title={Studies of independence and conformity: I. A minority of one against a unanimous majority.}, volume={70}, ISSN={0096-9753}, url={http://dx.doi.org/10.1037/h0093718}, DOI={10.1037/h0093718}, number={9}, journal={Psychological Monographs: General and Applied}, publisher={American Psychological Association (APA)}, author={Asch, Solomon E.}, year={1956}, pages={1--70} }

@article{banerjee1992herd, title={A Simple Model of Herd Behavior}, volume={107}, ISSN={1531-4650}, url={http://dx.doi.org/10.2307/2118364}, DOI={10.2307/2118364}, number={3}, journal={The Quarterly Journal of Economics}, publisher={Oxford University Press (OUP)}, author={Banerjee, A. V.}, year={1992}, month=Aug, pages={797--817} }

@article{bikhchandani1992fads, title={A Theory of Fads, Fashion, Custom, and Cultural Change as Informational Cascades}, volume={100}, ISSN={1537-534X}, url={http://dx.doi.org/10.1086/261849}, DOI={10.1086/261849}, number={5}, journal={Journal of Political Economy}, publisher={University of Chicago Press}, author={Bikhchandani, Sushil and Hirshleifer, David and Welch, Ivo}, year={1992}, month=Oct, pages={992--1026} }

@article{lorenz2011social, title={How social influence can undermine the wisdom of crowd effect}, volume={108}, ISSN={1091-6490}, url={http://dx.doi.org/10.1073/pnas.1008636108}, DOI={10.1073/pnas.1008636108}, number={22}, journal={Proceedings of the National Academy of Sciences}, publisher={National Academy of Sciences}, author={Lorenz, Jan and Rauhut, Heiko and Schweitzer, Frank and Helbing, Dirk}, year={2011}, month=May, pages={9020--9025} }

@article{kleinberg2021monoculture, title={Algorithmic monoculture and social welfare}, volume={118}, ISSN={1091-6490}, url={http://dx.doi.org/10.1073/pnas.2018340118}, DOI={10.1073/pnas.2018340118}, number={22}, journal={Proceedings of the National Academy of Sciences}, publisher={National Academy of Sciences}, author={Kleinberg, Jon and Raghavan, Manish}, year={2021}, month=May, pages = {e2018340118} }

@InProceedings{kim2025correlated,
  title = 	 {Correlated Errors in Large Language Models},
  author =       {Kim, Elliot Myunghoon and Garg, Avi and Peng, Kenny and Garg, Nikhil},
  booktitle = 	 {Proceedings of the 42nd International Conference on Machine Learning},
  pages = 	 {30038--30066},
  year = 	 {2025},
  editor = 	 {Singh, Aarti and Fazel, Maryam and Hsu, Daniel and Lacoste-Julien, Simon and Berkenkamp, Felix and Maharaj, Tegan and Wagstaff, Kiri and Zhu, Jerry},
  volume = 	 {267},
  series = 	 {Proceedings of Machine Learning Research},
  month = 	 {13--19 Jul},
  publisher =    {PMLR},
  url = 	 {https://proceedings.mlr.press/v267/kim25e.html}
}

@inproceedings{chen2025magicore,
    title = "{MA}g{IC}o{R}e: Multi-Agent, Iterative, Coarse-to-Fine Refinement for Reasoning",
    author = "Chen, Justin  and
      Prasad, Archiki  and
      Saha, Swarnadeep  and
      Stengel-Eskin, Elias  and
      Bansal, Mohit",
    editor = "Christodoulopoulos, Christos  and
      Chakraborty, Tanmoy  and
      Rose, Carolyn  and
      Peng, Violet",
    booktitle = "Proceedings of the 2025 Conference on Empirical Methods in Natural Language Processing",
    month = nov,
    year = "2025",
    address = "Suzhou, China",
    publisher = "Association for Computational Linguistics",
    url = "https://aclanthology.org/2025.emnlp-main.1660/",
    doi = "10.18653/v1/2025.emnlp-main.1660",
    pages = "32663--32686",
    ISBN = "979-8-89176-332-6"
}

@inproceedings{lightman2024verify,
  title={Let's verify step by step},
  author={Lightman, Hunter and Kosaraju, Vineet and Burda, Yuri and Edwards, Harrison and Baker, Bowen and Lee, Teddy and Leike, Jan and Schulman, John and Sutskever, Ilya and Cobbe, Karl},
  booktitle={International Conference on Learning Representations},
  volume={2024},
  pages={39578--39601},
  year={2024},
  url={https://proceedings.iclr.cc/paper_files/paper/2024/hash/aca97732e30bcf1303bc22ac3924fd16-Abstract-Conference.html}
}

\appendix
\crefalias{section}{appendix}
\section{Implementation Details}
\label{app:details}

Recall that in \cref{sec:mapm}, we describe \method{} as six steps over a pool of sampled attempts.
\cref{tab:hparams} lists the settings we use in all experiments.
We use $N = 3$ agents and $k = 15$ attempts per question (five per agent), and we also run pools of $k = 3$ and $k = 30$ attempts for the analysis in \cref{sec:when}.
The market maker is LMSR \citep{hanson2003combinatorial,hanson2007lmsr} with liquidity $b = 10$, every agent receives $B = 10$ chips per question, and the chips are reset for the next question.
The market runs for at most two rounds.
In each round, an agent is called once and checks one condensed solution per listed answer, written by a different model and presented with shuffled labels.

\noindent\textbf{Decoding and Hardware.}
We serve the three models with vLLM 0.30.0\footnote{\url{https://github.com/vllm-project/vllm}} through an OpenAI-compatible server.
All three models use FP8 weights and compute in bfloat16.
For sampling and condensing, we set the temperature to $0.7$ and top-$p$ to $1.0$, disable top-$k$, use no system prompt, and enable thinking at the highest setting.
The maximum output length is 32,768 tokens, which includes the thinking tokens, and the context length is 65,536 tokens.
We run the experiments on NVIDIA RTX A6000 (48 GB) and A100 GPUs.

\noindent\textbf{Condensing the Attempts.}
Recall that in Step 1 of \cref{sec:mapm}, every attempt is condensed into a short solution.
The model that wrote an attempt also condenses it, so a pool of 15 attempts needs 15 condensing calls, and these calls use the same decoding settings as sampling.
The condensing prompt (\cref{fig:condense-prompt}) contains the question and the model's own reasoning and final response.
When the reasoning is long, we keep its first 10,000 and its last 50,000 characters.
The prompt lets the model continue an unfinished attempt or correct a mistake, so the answer of an attempt can change during condensing.
We take the answer of an attempt from its condensed solution.
If the condensed solution has no answer, we use the answer and the response of the original attempt, and an attempt with no answer in either of them does not enter the pool.
Before we show a condensed solution to a trader, we remove its confidence line, and we do not show the name of the model that wrote it.
Note that we wrote the condensing prompt for a discussion among three agents and reuse it in \method{}, so it mentions two other expert agents.

\noindent\textbf{Grouping the Answers.}
We take the answer of a response from its last \texttt{\textbackslash boxed\{\}} and group the answers with the same equivalence check that the grader uses.
On the multiple-choice benchmarks, two answers are the same if they choose the same option letter.
On ARC-AGI-1 and ARC-AGI-2, two answers are the same only if their grids are identical.
On HLE and BeyondAIME, we first compare the normalized strings, for which we remove LaTeX text wrappers and spacing commands, lowercase the string, merge whitespace, and drop a final period.
If the two strings differ, we use Math-Verify\footnote{\url{https://github.com/huggingface/Math-Verify}} to check whether the two answers are mathematically equivalent.
We group the answers greedily in the order of the attempts and compare each answer with the first member of every existing group.
We sort the groups by size, and when two groups have the same size, the group that appears earlier comes first.

\noindent\textbf{Executing the Orders.}
In each round, the three traders submit their orders at the same time and see only the current prices and the number of shares that their chips would buy.
Traders can only buy, and the two rounds share the budget of $B = 10$ chips.
After we collect the orders of a round, we split every order into pieces of $0.5$ chips and execute the pieces in a round-robin over a random order of the traders, updating the LMSR prices after every piece.
We seed the random order with the question and the round, so the orders of the two rounds are drawn independently.
The second round opens only when the first choices of the three traders differ, where the first choice of a trader is the answer with its highest belief.
When the market closes, \method{} returns the listed answer with the highest price.
We break ties by the attempt count and then by a seeded coin flip.

\noindent\textbf{Questions Without a Market.}
\method{} returns an answer without calling the traders in two cases, namely when the pool contains a single distinct answer and when only one answer is reached by at least two attempts.
If no answer is reached by at least two attempts, \method{} lists all distinct answers and runs the market as usual.
If none of the 15 attempts has an answer after condensing, \method{} has no output, and we count the question as incorrect.
In our evaluation, we also skip the trader calls when none of the listed answers is correct, and we count the question as incorrect.
Skipping these calls does not change the accuracy, because \method{} can only return a listed answer.
However, it uses the ground-truth answer, and the token counts in \cref{fig:tokens} do not include the trader calls on these questions.

\begin{table}[h]
\centering
\small
\renewcommand{\arraystretch}{1.15}
\setlength{\tabcolsep}{4pt}
\begin{tabular}{lc}
\toprule
\textbf{Setting} & \textbf{Value} \\
\midrule
Number of agents ($N$) & 3 \\
Sampled attempts ($k$) & 15 (5 per agent) \\
Listing threshold & $n_j \geq 2$ \\
Market maker & LMSR \\
Liquidity ($b$) & 10 \\
Chips per agent ($B$) & 10 \\
Opening shares ($q_j$) & $b \log (n_j + 1)$ \\
Trading rounds & at most 2 \\
Feedback before round 2 & prices only \\
Order execution & pieces of 0.5 chips \\
\midrule
Decoding temperature & 0.7 \\
Top-$p$ & 1.0 \\
Maximum output tokens & 32,768 \\
Context length & 65,536 \\
Weight precision & FP8 \\
\bottomrule
\end{tabular}
\caption{Configurations and hyperparameters.}
\label{tab:hparams}
\end{table}

\noindent\textbf{Baselines.}
Task-Best Model, Best-of-$k$ \citep{lightman2024verify}, and Self-Consistency \citep{wang2023selfconsistency} use the strongest of the three models on each benchmark.
Best-of-$k$ returns the sample whose final answer has the highest log-probability among $k = 40$ samples.
\citet{lightman2024verify} score the solutions with a trained reward model, and we use the log-probability that the model assigns to its own answer, which needs no additional model calls.
We record the token log-probabilities during sampling and keep those of the tokens inside the last \texttt{\textbackslash boxed\{\}}.
On the multiple-choice benchmarks, the score of a sample is the log-probability of the option letter token.
On the other benchmarks, the score is the sum of the log-probabilities of all answer tokens.
We break ties by the earliest sample, and a sample without a boxed answer is not scored.
If none of the $k$ samples has an answer, we count the question as incorrect.
Self-Consistency returns the most frequent answer among $k = 40$ samples.
For MoA \citep{wang2025moa}, we use the full three-layer architecture.
In the first layer, each of the three models answers the question once.
In the second layer, each model synthesizes the first-layer responses with the aggregate-and-synthesize system prompt of the authors.
In the third layer, Gemma synthesizes the second-layer responses, and its output is the answer of MoA.
For ReConcile \citep{chen2024reconcile}, the three models answer independently and then discuss for up to three rounds, and they stop early when their three answers agree.
The team answer is the confidence-weighted vote of the last round, and we do not use convincing samples.
Voting and Discussion in \cref{sec:analysis} use the same pool of attempts as \method{}.

\section{Shares and Payoffs Under LMSR}
\label{app:lmsr}

Recall that in \cref{sec:lmsr}, we state how many shares a trader receives for a given number of chips.
LMSR charges for a trade through the cost function
\begin{equation*}
    C(q) = b \log \sum_{i=1}^{m} \exp(q_i / b),
\end{equation*}
where $q = (q_1, \ldots, q_m)$ holds the shares sold so far.
The price in \cref{eq:price} is the derivative of $C$ with respect to $q_j$.
A trader who buys $\Delta$ shares of $a_j$ pays
\begin{equation*}
    C(q + \Delta e_j) - C(q) = b \log \left( 1 - p_j + p_j e^{\Delta / b} \right)
\end{equation*}
chips, where $e_j$ is the $j$-th unit vector.
Setting this cost to $c$ and solving for $\Delta$ gives \cref{eq:shares}.
If $a_j$ is correct, each share pays one chip, so the trader's net payoff is $\Delta_j(c) - c$ chips, and if $a_j$ is incorrect, the trader loses the $c$ chips.

\noindent\textbf{Worked Example.}
In \cref{fig:method}, the listed answers are reached by 7, 4, and 2 attempts, so the opening shares $q_j = b \log(n_j + 1)$ give the opening prices $8/16 = 0.50$, $5/16 \approx 0.31$, and $3/16 \approx 0.19$.
With $b = 10$, \cref{eq:shares} gives $\Delta(1) = 1.91$ shares for one chip on the majority answer and $\Delta(1) = 4.45$ shares for one chip on the answer with two attempts.
Five chips on the latter buy $14.95$ shares.
A trader who is right about the cheapest answer therefore earns more than twice as much per chip as a trader who is right about the favorite.
If one agent spends all 10 chips on the cheapest answer, its price rises from $0.19$ to $0.70$.

\section{Prompts}
\label{app:prompt}

Recall that in Step 4 of \cref{sec:mapm}, each agent receives the listed answers, their prices, and one condensed solution per answer.
\cref{fig:prompt} shows the prompt for one trader in the first round, filled in with the running example.
One block of the form ``Answer $j$'' is included for every listed answer.

\begin{figure*}[t]
\centering
\begin{minipage}{0.92\linewidth}
\begin{example*}[Trader Prompt (Round 1)]
\begin{lstlisting}[basicstyle=\ttfamily\small, breaklines=true, columns=fullflexible, keepspaces=true]
You are one of three traders in a prediction market on the question below.
Each listed answer was reached by at least two independent attempts. One share of an
answer pays 1 chip if that answer is correct and 0 otherwise. If none of the listed
answers is correct, the market is void and every chip is refunded.

Answer 1 (final answer: 14). Price 0.19: 1 chip buys 4.45 shares, 5 chips buy 14.95.
<condensed solution>
...
You have 10 chips for this question. Check each solution yourself before you trade.
Cheap answers pay more when they are right. End with:
BELIEF 1: <0-100>   (one line per answer)
BUY <answer> <chips> (zero or more lines, at most 10 chips in total)
\end{lstlisting}
\end{example*}
\end{minipage}
\caption{The prompt for one trader in the first (sealed) round of \method{}.}
\label{fig:prompt}
\end{figure*}

Recall that in Step 1 of \cref{sec:mapm}, each agent condenses its own attempts.
\cref{fig:condense-prompt} shows the condensing prompt.
The final-answer instruction asks for the letter of the answer choice on the multiple-choice benchmarks and for the complete output grid on ARC-AGI-1 and ARC-AGI-2.

\begin{figure*}[t]
\centering
\begin{minipage}{0.92\linewidth}
\begin{example*}[Condensing Prompt]
\begin{lstlisting}[basicstyle=\ttfamily\small, breaklines=true, columns=fullflexible, keepspaces=true]
<question>

Below is your own earlier attempt at this question: your reasoning, then your final
response.

<attempt>
<reasoning>

--- final response ---
<response, or "(none: you ran out of budget before answering)">
</attempt>

You will soon discuss this question with two other expert agents. Prepare by condensing
your attempt into a clear chain of thought of roughly 1,000 tokens (somewhat shorter or
longer is fine): keep the key steps, facts and calculations, and note any step you are
unsure about. If the attempt did not finish, or you now see a mistake in it, you may
continue or correct it. End with your confidence on its own line as
'CONFIDENCE: <0-100>%' (your honest estimate of the probability that your answer is
correct), then <your final answer> within \boxed{}.
\end{lstlisting}
\end{example*}
\end{minipage}
\caption{The prompt with which each agent condenses its own attempt. Text in angle brackets is filled in for each attempt.}
\label{fig:condense-prompt}
\end{figure*}

\section{Dataset Statistics and Licenses}
\label{app:data}

\cref{tab:data} lists the benchmarks used in this study.
All the datasets are in English and are used in a fashion consistent with their intended use.
On HLE, we use the 2,158 text-only questions.
On MMLU-Pro and SuperGPQA, we use a random subset of 1,000 questions each.

\begin{table}[h]
\centering
\small
\setlength{\tabcolsep}{3.5pt}
\renewcommand{\arraystretch}{1.15}
\begin{tabular}{llcc}
\toprule
\textbf{Dataset} & \textbf{Format} & \textbf{Size} & \textbf{License} \\
\midrule
HLE & Open-ended & 2,158 & MIT \\
BeyondAIME & Open-ended & 100 & CC0 1.0 \\
ARC-AGI-1 & Open-ended & 400 & Apache 2.0 \\
ARC-AGI-2 & Open-ended & 120 & Apache 2.0 \\
GPQA-Diamond & Multiple-choice & 198 & CC BY 4.0 \\
MMLU-Pro & Multiple-choice & 1,000 & MIT \\
SuperGPQA & Multiple-choice & 1,000 & ODC-BY \\
\bottomrule
\end{tabular}
\caption{The statistics and licenses of the datasets used in this study. Size is the number of evaluation questions, or the number of public evaluation tasks for ARC-AGI-1 and ARC-AGI-2.}
\label{tab:data}
\end{table}

\end{document}